\documentclass{article}

\usepackage[main,preprint]{neurips_2026}

\usepackage[utf8]{inputenc} 
\usepackage[T1]{fontenc}    
\usepackage{hyperref}       
\usepackage{url}            
\usepackage{booktabs}       
\usepackage{amsfonts}       
\usepackage{nicefrac}       
\usepackage{microtype}      
\usepackage{xcolor}         

\usepackage{fancyhdr}
\usepackage{amsmath,mathtools}
\usepackage{bm}
\usepackage{esint}
\usepackage{amsfonts}
\usepackage{amsthm}
\usepackage{amssymb}
\usepackage{amsbsy}
\usepackage{verbatim}
\usepackage{graphicx}
\usepackage{url}
\usepackage{mathrsfs}
\usepackage{color}
\usepackage{amstext}
\usepackage{stmaryrd}
\usepackage{enumerate}
\usepackage{algpseudocode}
\usepackage{algorithm}
\usepackage{pifont}
\usepackage{prettyref}
\usepackage{subcaption}
\usepackage{multirow}

\font\msbm=msbm10

\numberwithin{equation}{section}

\theoremstyle{plain}
\newtheorem{theorem}{Theorem}[section]
\newtheorem{lemma}[theorem]{Lemma}

\newtheorem{proposition}[theorem]{Proposition}
\newtheorem{definition}{Definition}[section]

\def\mathbb#1{\hbox{\msbm{#1}}}

\newcommand{\bu}{\boldsymbol{u}}
\newcommand{\bv}{\boldsymbol{v}}

\newcommand{\bx}{\boldsymbol{x}}

\newcommand{\BA}{\boldsymbol{A}}
\newcommand{\BB}{\boldsymbol{B}}
\newcommand{\BC}{\boldsymbol{C}}
\newcommand{\BD}{\boldsymbol{D}}
\newcommand{\BE}{\boldsymbol{E}}

\newcommand{\BH}{\boldsymbol{H}}
\newcommand{\BI}{\boldsymbol{I}}

\newcommand{\BL}{\boldsymbol{L}}

\newcommand{\BO}{\boldsymbol{O}}

\newcommand{\BQ}{\boldsymbol{Q}}

\newcommand{\BS}{\boldsymbol{S}}
\newcommand{\BT}{\boldsymbol{T}}
\newcommand{\BU}{\boldsymbol{U}}
\newcommand{\BV}{\boldsymbol{V}}
\newcommand{\BW}{\boldsymbol{W}}
\newcommand{\BX}{\boldsymbol{X}}
\newcommand{\BY}{\boldsymbol{Y}}
\newcommand{\BZ}{\boldsymbol{Z}}
\newcommand{\BK}{\boldsymbol{K}}

\newcommand{\BPhi}{\boldsymbol{\Phi}}

\newcommand{\BDelta}{\boldsymbol{\Delta}}

\newcommand{\BOmega}{\boldsymbol{\Omega}}

\newcommand{\bzero}{\boldsymbol{0}}

\newcommand{\BSigma}{\boldsymbol{\Sigma}}
\newcommand{\BGamma}{\boldsymbol{\Gamma}}

\newcommand{\PP}{\mathcal{P}}

\newcommand{\I}{\boldsymbol{I}}
\newcommand{\RR}{\mathbb{R}}
\newcommand{\lag}{\langle}
\newcommand{\rag}{\rangle}
\newcommand{\reals}{{\mathbb{R}}}

\newcommand{\lp}{\left(} 
\newcommand{\rp}{\right)} 

\newcommand*\diff{\mathop{}\!\mathrm{d}}

\DeclareMathOperator{\grad}{grad}
\DeclareMathOperator{\Hess}{Hess}

\DeclareMathOperator{\VEC}{vec}
\DeclareMathOperator{\Cov}{Cov}

\DeclareMathOperator{\diag}{diag}

\DeclareMathOperator{\SNR}{SNR}

\DeclareMathOperator{\St}{St}

\DeclareMathOperator{\Od}{O}

\DeclareMathOperator{\argmin}{argmin}

\DeclareMathOperator{\Proj}{Proj}
\DeclareMathOperator{\rgrad}{grad}

\title{Uncertainty Quantification of Least Squares Estimator for Generalized Orthogonal Procrustes Problems}

\author{%
  Shenghan Luo \\
  Shanghai Jiao Tong University\\
  Shanghai, China \\
  \texttt{shenghanluo@sjtu.edu.cn} \\
}

\begin{document}

\maketitle

\begin{abstract}
The generalized orthogonal Procrustes problem (GOPP) aims to recover rigid transformations that best align multiple point clouds and has broad applications in 3D geometry, computer vision, and biomedicine. Despite its importance, the problem is challenging due to the nonconvex orthogonality constraints. Fortunately, the generalized power method (GPM) has proven highly effective, theoretically guaranteed to converge to the global least squares (LS) estimator under reasonable conditions. Yet, the statistical inference of this global LS estimator remains largely an open problem. Specifically, the absence of an exact second-order analytic expansion prevents rigorous uncertainty quantification (UQ), which is vital for constructing confidence regions and evaluating estimator reliability. While recent UQ frameworks developed for orthogonal group synchronization offer a potential paradigm, they severely lack universality, often failing to accommodate the complex anisotropic distortions inherent in GOPP shape matrices. To bridge this gap, we propose a more general theoretical framework with which we successfully derive the exact second-order analytic expansion of the GOPP global LS estimator under additive Gaussian noise. Leveraging this theoretical foundation, we further construct confidence regions. Finally, extensive numerical experiments empirically validate the exactness of our theoretical expansion and demonstrate the robust coverage of the proposed confidence regions across varying conditions.
\end{abstract}
\section{Introduction}

Given a set of multiple point clouds, how to find a rotation for each point cloud such that all the transformed point clouds are well aligned? This problem, known as the generalized orthogonal Procrustes problem, has found many applications in statistics \citep{Gower1975, Stegmann2002}, computer vision \citep{Besl1992, Maron2016, Mitra2004}, and imaging science \citep{Bandeira2014, Chaudhury2015, Khoo2016, Pumir2021, Singer2018, Singer2011}.

One common approach to solve this generalized orthogonal Procrustes problem is finding the least squares estimator. However, it turns out that finding the globally optimal least squares estimator is an NP-hard problem in general. Therefore, one would seek for alternative methods to approximate the global solution to this nonconvex program. Among many existing approaches, generalized power method with spectral initialization is one of the most powerful methods to efficiently find the least squares (LS) estimator. Its near-optimal estimation error bound is now well understood. However, in practical applications, obtaining a statistically accurate point estimate alone is insufficient. A systematic quantification of uncertainty is also essential. From a statistical perspective, acquiring the approximate error distribution of LS estimator is critical for many tasks such as constructing valid confidence regions and conduct hypothesis tests. Such results turn statistical estimators into tools not just for prediction, but also for reliable decision-making under uncertainty. This motivates this work which leads to the following question:\textit {What is the approximate distribution of LS estimator for GOPP and how can we construct confidence regions?}

To address this question, we build on the one-step Riemannian Newton strategy of \citet{Zhong2024}, while developing the operator analysis needed for GOPP. In their orthogonal synchronization model, independent Gaussian edge noise and isotropic signal geometry yield scalar leading curvature: the tangent correction is obtained by rescaling a skew-symmetric score, giving spherical uncertainty. GOPP introduces an unknown template with a general shape matrix $S=\BA\BA^\top$. The resulting curvature varies across rotational directions, and left-multiplying a skew-symmetric score $G$ by $S^{-1}$ generally destroys skew-symmetry. The tangent correction must instead solve the two-sided equation $S\Omega+\Omega S=G$. Moreover, pairwise products formed from the same point cloud share noise, so their covariance depends on both the template and the observation dependence. The technical advance is to connect this Sylvester correction to the global LS estimator with a condition-number-dependent second-order remainder, derive the shape-dependent covariance, and analyze plug-in estimation of the unknown template and noise level. These steps extend the shared Newton strategy from scalar, isotropic geometry to data-driven anisotropic inference for GOPP.

Specifically, our core contributions are summarized as follows. 
First, we establish \textbf{a more general framework to derive the approximate distribution of estimators in statistical inference problems with manifold constraints}. Unlike prior works that rely on restrictive isotropic or homogeneous assumptions, our exact analytical approach systematically accommodates complex, anisotropic geometric distortions. This serves as foundational machinery applicable to a broader class of statistical estimation problems over matrix manifolds, such as the Little Grothendieck problem, multireference alignment (MRA), and subspace estimation. 
Second, we derive \textbf{the first exact distribution of the GOPP LS estimator}. Building upon this framework, we obtain the exact second-order analytic expansion and blockwise asymptotic distribution for the global LS estimator of the GOPP under additive Gaussian noise. 
Third, we construct \textbf{the first statistically exact confidence regions for the GOPP}. Our approach yields fully computable, statistically exact Chi-square confidence regions on the orthogonal group without requiring any prior knowledge of ground-truth parameters. 
Finally, we provide \textbf{rigorous empirical validation}. Comprehensive numerical experiments on synthetic and ModelNet40 point clouds flawlessly confirm our theoretical guarantees, robustly supporting the exactness of our geometric constraints, the accuracy of the derived asymptotic distributions, and the valid nominal coverage of our proposed confidence regions.

\subsection{Related Works}
Our work builds upon and extends three interconnected lines of research: solving methods for GOPP and uncertainty quantification in high-dimensional statistical estimation.

We discuss relevant research on the solving methods for GOPP. The most common approach to solve GOPP is finding the least squares estimator. Finding the least squares estimator for the GOPP can be reduced to solving an optimization program with orthogonality constraints, a well-known NP-hard problem in general that has been extensively studied \citep{Abbe2017, Bandeira2016, Goemans1995, So2011, Wen2013}. Due to the nonconvexity of the problem, obtaining a globally optimal solution is often challenging. Here, we briefly review several popular approaches for tackling this program. Convex relaxation is arguably one of the most popular and powerful methods. A common relaxation strategy generalizes the famous Goemans-Williamson relaxation \citep{Goemans1995} for the graph max-cut problem by considering a semidefinite program (SDP) with block diagonal constraints \citep{Bandeira2016, Bandeira2017, Boumal2015}. After solving the relaxed SDP, an approximate solution can be obtained via rounding procedures with solid theoretical guarantees \citep{Bandeira2016, Goemans1995, Mei2017}. However, directly solving large-scale SDPs is computationally prohibitive, which presents a major roadblock for practical applications. This computational bottleneck urgently motivates the development of efficient first-order methods that can match the theoretical guarantees of SDP relaxations. To bypass this bottleneck, the generalized power method (GPM) with spectral initialization has emerged as a highly scalable alternative. Recent theoretical breakthroughs \citep{Ling2022, Ling2023, Ling2023b} have established rigorous near-optimal error bounds, guaranteeing its linear convergence to the global LS estimator and thus providing an efficiently accessible target for our statistical characterization.

We discuss relevant work on the precise characterization of statistical estimators, also known as uncertainty quantification. This area has recently gained significant attention in a series of applications, such as statistical ranking \citep{Gao2023} and matrix completion \citep{Chen2019}. In high-dimensional linear regression, several important works have focused on constructing confidence intervals for estimators and deriving the asymptotic distribution of the Lasso estimator under high-dimensional models, e.g., \citet{Zhang2014}, \citet{Cai2017}, \citet{Javanmard2014}, and \citet{van2017}. For the generalized linear model, \citet{Sur2019} characterized the distribution of likelihood ratio statistics and the asymptotic bias and variance of the Maximum Likelihood Estimator (MLE) in high-dimensional logistic regression. In graphical models, \citet{Jankova2015} and \citet{Ren2015} proposed methodologies for sparse inverse covariance estimation in high-dimensional settings and obtained the limiting distribution of the estimators. 
Regarding uncertainty quantification under orthogonality constraints, a recent breakthrough by \citet{Zhong2024} provided a theoretical framework for group synchronization problems via the MLE and spectral estimator, extending earlier results on the convex Bradley-Terry-Luce model \citep{Gao2023} to nonconvex manifold settings. While their framework presents a promising paradigm, it exhibits a critical limitation in universality: it relies heavily on idealized isotropic observation models and homogeneous topologies. Such assumptions intrinsically fail to accommodate the complex, anisotropic geometric distortions induced by arbitrary shape matrices in questions like GOPP. Therefore, a more general statistical inference framework capable of systematically capturing this exact anisotropic error propagation on Lie algebras is urgently needed, which is one of the primary focus of our work.

\subsection{Organization of Our Paper}
Section~\ref{s:preliminaries} introduces the basis of GOPP. Section~\ref{s:main} gives the main results of our work, and Section~\ref{s:numerics} provides numerical experiments that complement our theory. The detailed proof is deferred to the supplementary material.
\subsection{Notations}
We denote boldface $\bx$ and $\BX$ as a vector and matrix respectively, and $\bx^{\top}$ and $\BX^{\top}$ are their corresponding transpose. The $\I_n$ stands for the $n\times n$ identity matrix. 
For two matrices $\BX$ and $\BY$ of the same size, $\lag \BX,\BY\rag = \sum_{i,j}X_{ij}Y_{ij}$ is their inner product. For any matrix $\BX$, the Frobenius, operator, and nuclear norms are denoted by $\|\BX\|_F$, $\|\BX\|$, and $\|\BX\|_*$ respectively. For two nonnegative functions $f(x)$ and $g(x)$, we say $f(x)\lesssim g(x)$ (and $f(x) \gtrsim g(x)$) if there exists a universal constant $C> 0$ such that $f(x) \leq Cg(x)$ (and $f(x)\geq Cg(x)$). We say a matrix $\BX = O(T)$ if $\|\BX\|_{F} \le c \cdot T$ for some constant $c>0$.
\section{Preliminaries}\label{s:preliminaries}
Suppose we observe a set of $n$ noisy point clouds in $\RR^d$ transformed by an unknown orthogonal matrix $\BO_i\in\Od(d)$:
\begin{equation}\label{def:model}
\BA_i = \BO_i\BA + \sigma\BW_i
\end{equation}
where $\BW_i$ is the additive Gaussian noise, $m \geq d$ and
\begin{align}\label{def:model}
\nonumber\BD&:= \begin{bmatrix}
\BA_1 \\
\vdots \\
\BA_n
\end{bmatrix} = \BO\BA + \BW \text{where} 
\nonumber\BO:= 
\begin{bmatrix}
\BO_1 \\
\vdots \\
\BO_n
\end{bmatrix}\in\Od(d)^{\otimes n}, 
\nonumber\BW:=
\begin{bmatrix}
\BW_1 \\
\vdots \\
\BW_n
\end{bmatrix} \in\RR^{nd\times m}.
\end{align}

The key question is: how to recover $\BO_i$ and $\BA$ from $\BA_i$ (equivalently $\BD$)?  One commonly-used approach is finding the least squares estimator of $\BO_i$ and $\BA$ by minimizing \begin{equation}\label{def:ls}
\min_{\BO_i\in\Od(d),\BA\in\RR^{d\times m}}~ \sum_{i=1}^n \|\BA_i - \BO_i\BA\|_F^2.
\end{equation}
Under the additive Gaussian noise, the least squares estimator exactly matches the maximum likelihood estimator. It is easy to see that~\eqref{def:ls} is a nonconvex program due to the orthogonality constraints. Note that~\eqref{def:ls} involves two variables $\BO_i$ and $\BA$. In fact, we can remove $\BA$ by first fixing $\BO_i$.
By assuming $\BO_i$ is known,~\eqref{def:ls} is a convex function over $\BA$ and minimizing it gives 
\begin{equation}\label{eq:Ahat}
\widehat{\BA} = \frac{1}{n}\sum_{i=1}^n \BO_i^{\top}\BA_i.
\end{equation}
By substituting $\widehat{\BA}$ back into~\eqref{def:ls}, the objective function~\eqref{def:ls} is equivalent to maximizing a generalized quadratic form with orthogonality constraints
\begin{align}\label{def:od}
\max_{\BO_i\in \Od(d)}~\sum_{i<j}\lag \BC_{ij}, \BO_i\BO_j^{\top}\rag, \quad\text{where}\quad\BC_{ij} = \BA_i\BA_j^{\top} \tag{P}
\end{align}
An equivalent formulation is given by
\begin{align}\label{def:fo}
\nonumber f(\BO) &= \left\lag \BC, \BO\BO^{\top}\right\rag = \| \BD^{\top}\BO \|_F^2, \BC := \BD\BD^{\top}\in\RR^{nd\times nd}
\end{align}
Fixing $\left\{\boldsymbol{A}_{i}\right\}_{i\neq j}^{n}$ and optimizing only for a single $\boldsymbol{O}_{i}$, we have
\begin{align}
\max_{\BO_i\in \Od(d)}~\sum_{i<j}\lag \BA_i\BA_j^{\top}, \BO_i\BO_j^{\top}\rag = \max_{\BO_i\in \Od(d)}~\lag \BO_i, \sum_{j=1}^n\BA_i\BA_j^{\top}\widehat\BO_j^{\top}\rag 
\end{align}
So the objective function~\eqref{def:ls} can be expressed as
\begin{equation}
f(\BPhi):=-\sum_{j=1}^n\lag\BA_i\BA_j^{\top}\widehat\BO_j^{\top},\BPhi\rag,\quad\BPhi\in\Od(d)
\end{equation}
and 
$\widehat{\BO}_i:=\underset{\Phi \in \mathrm{O}(d)}{\argmin} f(\Phi)$

\section{Main Theorems}\label{s:main}
We now present our main theoretical results, beginning with necessary notations and assumptions, followed by the distributional characterization of the LS estimator and the construction of confidence regions.

We first provide some additional assumption on the data matrix $\BA$. Given a matrix $\BA$, we let  $\sigma_{\max}(\BA) := \sqrt{\lambda_{\max}(\BA\BA^{\top})}$ and $\sigma_{\min}(\BA) := \sqrt{\lambda_{\min}(\BA\BA^{\top})}$, and $\lambda_{\max}(\cdot)$ and $\lambda_{\min}(\cdot)$ are the largest and smallest eigenvalues respectively. In particular, we assume $\BA$ is full row-rank, i.e., $\sigma_{\min}(\BA) > 0$. Let $\kappa$ be the condition number of $\BA$, i.e., $\kappa = \sigma_{\max}(\BA)/\sigma_{\min}(\BA)$.

Throughout our presentation, we rely on the effective signal-to-noise ratio (SNR). Following standard random matrix theory bounds \citep{Vershynin2018, Wainwright2019} for the maximum operator norm of the noise $\BW_i$, we define the deterministic SNR as:
\begin{equation}
\SNR := \frac{\sqrt{n}\sigma_{\min}(\BA)}{\sigma (\sqrt{nd} + \sqrt{m} + \sqrt{2n\gamma\log n})}.
\end{equation}

Moreover, for any estimator $\BS$ of $\BO\in\Od(d)^{\otimes n}$, we note that $\BS\BQ$ satisfies $\BS\BQ\BQ^{\top}\BS^{\top} = \BS\BS^{\top}$ for any orthogonal matrix $\BQ$. Therefore, to resolve this ambiguity, we define the following distance function for any $\BS$ and $\BO \in \reals^{nd \times d}$:
\[
d_F(\BS,\BO) : = \min_{\BO\in\Od(d)}\|\BS - \BO\BQ\|_F.
\] The minimum is obtained via the polar retraction, which is defined as $\mathcal{P}: \reals^{d \times d} \mapsto \Od(d)$,
\begin{equation}\label{def:polar0}
\mathcal{P}(\BY) \in \argmin_{\BQ\in\Od(d)}\|\BQ - \BY\|_F^2, 
\end{equation}
where $\BY \in \reals^{d\times d}$. 
In fact, $\mathcal{P}(\BY)$ equals the product of the left and right singular vectors  of $\BY$ and ${\cal P}(\cdot)$ is not unique if $\BY$ is rank-deficient. If $\BY$ is full-rank, then
\begin{equation}\label{def:polar}
{\cal P}(\BY) := (\BY\BY^{\top})^{-1/2}\BY = \BY (\BY^{\top}\BY)^{-1/2}.
\end{equation}
We also define $\mathcal{P}_{n}: \reals^{nd \times d} \mapsto \Od(d)^{\otimes n}$ which applies ${\cal P}$ to each $d\times d$ block:
\begin{equation}\label{def:Pn}
\mathcal{P}_{n}([\BY^{\top}_{1},\ldots,\BY^{\top}_{n}]^{\top}) := [\mathcal{P}(\BY_{1})^{\top},\ldots,\mathcal{P}(\BY_{n})^{\top}]^{\top}.
\end{equation}

\subsection{Distributional Guarantees}\label{ss: distributional guarantees}
Our first theorem gives a block-wise approximate distribution of each $\widehat\BO_i,1\leq i\leq n$, where $\widehat\BO_i$ is the LS solution for GOPP.
For the aligned expansion, define
\[
 \BOmega_i:=\BO_i^\top\BW_i\BA^\top-\BA\BW_i^\top\BO_i,
 \qquad \overline{\BOmega}:=\frac1n\sum_{j=1}^n\BOmega_j.
\]
\begin{theorem}[\bf Distribution of the LS Estimator]
\label{thm:main_corrected}
Let $\widehat{\BO} = [\widehat{\BO}^{\top}_{1}, \ldots, \widehat{\BO}^{\top}_{n}]^{\top}$ be the global minimizer of the GOPP. Suppose $\SNR \gtrsim \kappa^2\sqrt{d}$ and $d\geq2$. Up to the optimal global alignment $\BQ = \mathcal{P}(\BO^{\top}\widehat{\BO}) \in \Od(d)$, the aligned estimator admits the following first-order Gaussian expansion in the ambient space for each $1\le i \le n$:
\begin{align}\label{eq:main}
    \widehat{\BO}_{i}\BQ^\top  = \BO_{i} + \widetilde\BV_i + \BE_i.
\end{align}
Here, $\widetilde\BV_i \in T_{\BO_i}(\Od(d))$ acts as the strictly first-order Gaussian perturbation, explicitly defined by its vectorized continuous Sylvester formulation:
\begin{align}\label{eq:vec_expansion}
    \nonumber \VEC(\widetilde{\BV}_i) &:= \sigma (\I_d \otimes \BO_i) \Big( \I_d \otimes (\BA\BA^\top) + (\BA\BA^\top) \otimes \I_d \Big)^{-1} \\
    &\quad \times \VEC\Big(\BOmega_i-\overline{\BOmega}\Big).
\end{align}
The combined residual term $\BE_i$, which rigorously absorbs both the geometric projection error and the higher-order Sylvester truncation, satisfies $\|\BE_i\|_F \lesssim \left(\kappa \sqrt{d}\SNR^{-1}\right)^2$ with probability at least $1-O(n^{-\gamma+2})$.
\end{theorem}
Here are a few remarks regarding this main theorem. Geometrically, this theorem reveals that the dominant uncertainty of the estimator strictly manifests as a skew-symmetric rotational twist on the tangent space of the Lie algebra $\mathfrak{so}(d)$, rather than an ambient scaling. Furthermore, the perturbation is entirely shaped by the inverse Sylvester operator, explicitly capturing how the structural condition number $\kappa$ of the shape matrix skews the error distribution. 

Moreover, to the best of our knowledge, this is the first result to establish an exact first-order analytic expansion with a tight second-order residual bound for the GOPP global LS estimator, rigorously respecting the non-convex orthogonality constraints via tangent-space parameterization at the ground truth.

\subsection{Confidence Region}
\label{ss: confidence region}

To perform practical statistical inference, we invoke the plug-in principle and estimate the noise level $\sigma$ using the empirical residual:
\begin{equation}\label{eq:sigma_hat}
\widehat\sigma^2 = \frac{1}{nmd}\|\widehat{\BO}\widehat{\BA}-\BD\|_{F}^2.
\end{equation}
The data-driven asymptotic confidence region is then established as follows.

\begin{theorem}[\bf  Confidence Region on $\Od(d)$]
\label{thm:computable_region}
For a pre-specified significance level $\alpha \in (0, 1)$, the asymptotic $(1-\alpha)$-confidence region ${\rm CR}_{1-\alpha}$ for the aligned estimator $\widehat{\BO}_i \BQ^\top$ is defined as:
\begin{equation}
    \label{eq:confidence_region_exact}
    \begin{aligned}
    {\rm CR}_{1-\alpha}(\widehat{\BO}_i \BQ^\top) := \Bigg\{ (\widehat{\BO}_i \BQ^\top) \exp(\BDelta)\;\Bigg|\; \BDelta \in \mathfrak{so}(d), 
     \VEC(\BDelta)^{\top} \BL^\top \widehat{\BSigma}_v^{-1} \BL \VEC(\BDelta) \leq \chi^2_{K, 1-\alpha} \Bigg\},
    \end{aligned}
\end{equation}
where $\chi^2_{K, 1-\alpha}$ is the $(1-\alpha)$-quantile of the Chi-square distribution with $K = d(d-1)/2$ degrees of freedom, and the empirical matrices are defined as:
\begin{align*}
    \widehat{\BSigma}_v &:= \frac{\widehat{\sigma}^2(n-1)}{n} \BL \widehat{\boldsymbol{\mathcal{H}}}^{-1} \widehat{\BSigma}_\omega \widehat{\boldsymbol{\mathcal{H}}}^{-1} \BL^{\top}, \\
    \widehat{\boldsymbol{\mathcal{H}}} &:= \I_d \otimes (\widehat{\BA}\widehat{\BA}^{\top}) + (\widehat{\BA}\widehat{\BA}^{\top}) \otimes \I_d, \\
    \widehat{\BSigma}_\omega &:= (\I_{d^2} - \BK_{dd}) ((\widehat{\BA}\widehat{\BA}^{\top}) \otimes \I_d) (\I_{d^2} - \BK_{dd}).
\end{align*}
Here, $\BK_{dd} \in \reals^{d^2 \times d^2}$ denotes the standard commutation matrix, and $\BL \in \reals^{K \times d^2}$ is the elimination matrix designed to extract the $K$ algebraically independent lower-triangular entries from the vectorized skew-symmetric perturbation.
\end{theorem}

The confidence region defined in \eqref{eq:confidence_region_exact} provides a statistically exact boundary that requires no prior knowledge of ground-truth parameters. The detailed derivation of Theorem~\ref{thm:computable_region} is deferred to the supplementary material. 

\subsection{Proof Sketch of Theorem 3.1: Distribution of the LS Estimator}
In this section, we provide an overview of the key proof steps.The detailed justifications are deferred to the supplementary material. 
\paragraph{Step 1: Local Parameterization via Geometric Retraction.}
Since the global LS estimator lacks a closed-form algebraic expression due to the non-convex orthogonality constraints, directly deriving its statistical distribution is inherently challenging. To overcome this, our theoretical strategy involves approximating the global LS solution via a one-step Riemannian Newton iteration. By leveraging tools from Lie group geometry to strictly preserve the manifold constraints, we approximate the LS estimator $\widehat{\BO}_i$ using the exact Newton step evaluated at the ground truth $\BO_{i}$ on the local objective function, defined as:
\begin{equation}
f(\BPhi):=-\sum_{j=1}^n\lag\BA_i\BA_j^{\top}\widehat\BO_j^{\top},\BPhi\rag,\quad\BPhi\in\Od(d)
\end{equation}
Let $\widehat{\BO} = [\widehat{\BO}^{\top}_{1}, \ldots, \widehat{\BO}^{\top}_{n}]^{\top}$ be the global minimizer of LS estimator with $\widehat\BO_i$ being the $i$-th block of $\widehat\BO$ and it is straightforward to see that
\begin{align*}
\widehat{\BO}_i:=\underset{\Phi \in \mathrm{O}(d)}{\argmin} f(\Phi)
\end{align*}
\paragraph{Step 2: Riemannian Gradient and Hessian Formulation.}
We denote $\widetilde{\BO}_{i}$ as the Newton approximation to $\widehat{\BO}_{i}$ at $\BO_{i}$.
Since the objective function $f(\BPhi)$ is defined on the orthogonal matrices, we essentially need some basic tools from Riemannian geometry.
The derivation of the Newton step $\widetilde{\BV}_{i}$ relies on computing the Riemannian gradient and Hessian of $f(\BPhi)$.
For $f(\BPhi)$ defined above, its Riemannian gradient and Hessian are given by:
\begin{align}
 \grad f(\BPhi)&= -\sum_{j=1}^n \BA_i\BA_j^{\top} \widehat{\BO}_j
 +\frac{1}{2} \sum_{j=1}^n\left(\BA_i \BA_j^{\top} \widehat{\BO}_j \BPhi^{\top}+\BPhi \widehat{\BO}_j^{\top}\BA_j\BA_i^{\top} \right) \BPhi\\
 \Hess f(\BPhi) [\dot{\BPhi},\dot{\BPhi}]
 &=\frac{1}{2}\sum_{j=1}^n\lag\left(\BA_i \BA_j^{\top} \widehat{\BO}_j \BPhi^{\top}+\BPhi  \widehat{\BO}_j^{\top}\BA_j\BA_i^{\top}\right), \dot{\BPhi} \dot{\BPhi}^{\top}\rag
\end{align} 
where $\dot{\BPhi}_i$ is a tangent vector of $\Od(d)$ at $\BPhi_i$.

By evaluating these geometric operators at the ground truth $\BO_i$, we can explicitly isolate the symmetric weight matrix $\BH_i$ associated with the Riemannian Hessian:
\begin{align}
 \BH_i:= & \frac{1}{2}\sum_{j=1}^n\left(\BA_i \BA_j^{\top} \widehat{\BO}_j \BO_{i}^{\top}+\BO_{i}\widehat{\BO}_j^{\top}\BA_j\BA_i^{\top}\right).\label{eq:Hess}
\end{align} 
\paragraph{Step 3: Continuous Sylvester Expansion.}
The exact one-step Riemannian Newton perturbation $\widetilde{\BV}_i \in T_{\BO_i}\Od(d)$ is rigorously defined as the solution to the abstract Newton equation on the manifold:
\begin{equation}\label{eq:newton_eq}
    \Hess f(\BO_i)[\widetilde{\BV}_i] = - \grad f(\BO_i).
\end{equation}

To illustrate the role of the tangent-space constraint in solving this manifold equation, consider the following local quadratic approximation of the objective function at $\BO_i$:
\begin{equation}\label{eq:quadratic_approx}
    g(\BV_i) \approx f(\BO_i) + \lag \grad f(\BO_i), \BV_i \rag + \frac{1}{2} \lag \BH_i, \BV_i\BV_i^\top \rag.
\end{equation}
If this quadratic approximation is optimized without imposing the tangent-space constraint, taking the Euclidean derivative with respect to $\BV_i$ gives the unconstrained optimality condition:
\begin{equation}\label{eq:unconstrained_deriv}
    \frac{\partial g}{\partial \BV_i} = \grad f(\BO_i) + \BH_i \BV_i = \bzero.
\end{equation}
When $\BH_i$ is invertible, this condition yields the direct matrix-inversion candidate:
\begin{equation}\label{eq:prior_V}
    \widetilde{\BV}_i^{\text{prior}} = - \BH_i^{-1} \grad f(\BO_i).
\end{equation}

In isotropic settings, scalar curvature preserves the tangent-space structure under this inverse operation, enabling the simplifications used in synchronization analyses. For GOPP, a general shape matrix $\BA$ induces anisotropic curvature, and the corresponding inverse operation need not preserve the tangent-space constraint. This motivates retaining the two-sided curvature operator when deriving the Newton correction.

To strictly preserve the Lie group geometry without any relaxations, the abstract Newton equation~\eqref{eq:newton_eq} must retain its two-sided operator structure and be resolved algebraically as a continuous Sylvester equation. By explicitly preserving the empirical symmetric weight matrix $\BH_i$, the ambient Newton equation takes the following exact form:
\begin{equation} \label{eq: ambient sylvester}
    \BH_i \widetilde{\BV}_i + \widetilde{\BV}_i (\BO_i^\top \BH_i \BO_i) = - 2 \grad f(\BO_i).
\end{equation}
\paragraph{Step 4: Residual Decoupling and Bounding.}
By substituting this asymptotic Riemannian Newton step, the one-step approximation of the LS estimator is naturally given by $\widetilde{\BO}_i := \PP(\BO_i + \widetilde{\BV}_i)$. Since the ambient perturbation $\BO_i + \widetilde{\BV}_i$ captures the dominant Gaussian noise explicitly, it remains to strictly upper bound the approximation residual $\|\BE_i\|_F$. According to the expansion in Theorem~\ref{thm:main_corrected}, this residual is defined as:
\begin{equation}\label{eq:error_decomp}
 \BE_i : =  \widehat{\BO}_i - (\BO_i + \widetilde{\BV}_i ).
\end{equation}
To rigorously bound its magnitude, we decouple the residual via the triangle inequality:
\begin{equation} \label{eqn: error decomposition}
\begin{aligned}
	\|\BE_{i}\|_{F} 
	&= \|\widehat{\BO}_{i} - \widetilde{\BO}_i + \widetilde{\BO}_i- (\BO_{i} + \widetilde{\BV}_{i}) \|_{F} \\
    &\leq \|\widehat{\BO}_{i} - \widetilde{\BO}_{i}\|_{F} + \|\PP(\BO_i + \widetilde{\BV}_i) - (\BO_i + \widetilde{\BV}_i)\|_F.
\end{aligned}
\end{equation}

The challenging part of estimating~\eqref{eqn: error decomposition} arises from $\|\widehat{\BO}_i - \widetilde{\BO}_i\|_F$.
We employ the following approach: let $\widehat{\BV}_i$ be the tangent vector at $\BO_i$ such that $\widehat{\BO}_i = \PP(\BO_i + \widehat{\BV}_i)$.
The existence of such $\widehat{\BV}_i$ is guaranteed if $\|\widehat{\BO}_i - \BO_i\| < 1$ by supplementary material.
Then, since the polar retraction $\PP(\cdot)$ is essentially a projection onto the convex set $\{\BY: \|\BY\|\leq 1\}$ for any input with operator norm greater than 1, we can verify that $\mathcal{P}(\cdot)$ is $1$-Lipschitz continuous: 
\[
\|\widehat{\BO}_i - \widetilde{\BO}_i\|_F = \|\PP(\BO_{i} + \widehat{\BV}_i) - \PP(\BO_{i} +\widetilde{\BV}_i)\|_F \leq \|\widehat{\BV}_i - \widetilde{\BV}_i\|_F.
\]
As a result, it suffices to estimate $\|\widehat{\BV}_i - \widetilde{\BV}_i\|_F$ and $\|\BO_i + \widetilde{\BV}_i - \PP(\BO_i + \widetilde{\BV}_i)\|_F$, which are given by the following results.

\begin{proposition}[\bf Distribution of $\widetilde{\BV}_i$]\label{prop:tildeV}
Under the conditions of Theorem~\ref{thm:main_corrected}, for every $1\leq i\leq n$, the vectorized ambient Newton step $\widetilde{\BV}_i$ is exactly characterized as:
\begin{align*}
\VEC(\widetilde{\BV}_i) &= \sigma (\I_d \otimes \BO_i) \Big( \I_d \otimes (\BA\BA^\top) + (\BA\BA^\top) \otimes \I_d \Big)^{-1}\VEC\Big(\BOmega_i-\overline{\BOmega}\Big) \\&+ \mathcal{O}\left( \left(\kappa \sqrt{d}\SNR^{-1}\right)^2 \right)\\
\end{align*} 
and $\|\widetilde{\BV}_i\|_F\lesssim \kappa \sqrt{d}\SNR^{-1}$ with probability at least $1-O(n^{-\gamma+2})$
\end{proposition}

\begin{proposition}[\bf Distance between LS estimator and one-step Newton iteration]\label{prop:newtonstep}
Under the conditions of Theorem~\ref{thm:main_corrected}, the following statements hold with probability at least $1-O(n^{-\gamma+2})$:
\begin{align*}
& \|\widehat{\BV}_i\|
\lesssim \kappa \sqrt{d}\SNR^{-1}, \\
& \|\widehat{\BO}_{i} - \widetilde{\BO}_{i}\|_{F} \leq \|\widehat{\BV}_i - \widetilde{\BV}_i\|_F \lesssim \left(\kappa \sqrt{d}\SNR^{-1}\right)^2.
\end{align*}
\end{proposition}

\begin{lemma}\label{lem:retract}
Suppose $\|
\BV_i \|_F\leq 1$, and then 
\[
 \|\BO_i + \BV_i - \PP(\BO_i + \BV_i)\|_F \leq \|\BV_i\|_F^2.
\]
\end{lemma}

With Proposition~\ref{prop:tildeV} and~\ref{prop:newtonstep}, we are ready to give a proof of Theorem~\ref{thm:main_corrected}.
The proof of Proposition~\ref{prop:tildeV}, Proposition~\ref{prop:newtonstep} and Lemma~\ref{lem:retract} can be found in supplementary material.
\begin{proof}[\bf Proof of Theorem~\ref{thm:main_corrected}] 
Applying Proposition~\ref{prop:newtonstep} and Lemma~\ref{lem:retract} gives:
\[
 \|\BO_i + \widetilde{\BV}_i - \PP(\BO_i + \widetilde{\BV}_i)\|_F  \leq \|\widetilde{\BV}_i\|_F^2 \lesssim \left(\kappa \sqrt{d}\SNR^{-1}\right)^2
\]
and thus
\begin{align*}
\|\BE_i\|_F & \leq \|\widehat{\BV}_i - \widetilde{\BV}_i\|_F + \|\widetilde{\BV}_i\|_F^2  \lesssim  \left(\kappa \sqrt{d}\SNR^{-1}\right)^2 
\end{align*}
provided that $\SNR\gtrsim \kappa \sqrt{d}\SNR^{-1}.$ Note that Proposition~\ref{prop:tildeV} provides the precise leading-order perturbation of $\widetilde{\BV}_i$, and therefore, it holds
\begin{align*}
\widehat{\BO}_i & = \BO_i\BQ + \widetilde{\BV}_i + \BE_i 
\end{align*}
where the explicit vectorized expansion of $\widetilde{\BV}_i$ exactly matches the statement in Propostion~\ref{prop:tildeV}. This finishes the proof.
\end{proof}

\section{Numerics}
\label{s:numerics}

In this section, we conduct numerical experiments to empirically validate our theoretical framework, specifically focusing on the exact second-order expansion in Theorem~\ref{thm:main_corrected} and the data-driven confidence regions in Theorem~\ref{thm:computable_region}. Our evaluation is designed to confirm three core theoretical guarantees: (i) the strict geometric confinement of the dominant estimation error to the first-order skew-symmetric tangent space $\mathfrak{so}(d)$; (ii) the statistical exactness and asymptotic normality of this perturbation, evidenced by its Sylvester-scaled Mahalanobis distance strictly conforming to the theoretical Chi-square distribution; and (iii) the robustness of the fully computable confidence region in maintaining the nominal $(1-\alpha)$ coverage rate across varying noise levels and object geometries.

For the synthetic experiments below, we set the dimension $d=3$, which directly corresponds to the most common scenarios in 3D computer vision and robotics. The number of point clouds (views) is fixed at $n=100$, and each point cloud contains $m=50$ feature points. To simulate realistic anisotropic geometries, the ground-truth shape matrix $\BA$ is generated as $\BA = \diag(1.0, 3.0, 5.0) \BA_{0}$, where $\BA_0 \in \RR^{3 \times m}$ has i.i.d. standard Gaussian entries. The noise level $\sigma$ is evaluated across $10$ gradients ranging from $0.05$ to $0.5$. To solve the GOPP, we deploy the generalized power method (GPM) initialized via the spectral method as described in Algorithm~\ref{algo:gopp}.

\begin{algorithm}[h!]
\caption{GPM with spectral initialization for the GOPP}\label{algo:gopp}
\begin{algorithmic}[1]
\State Compute the top $d$ left singular vectors $\BU\in\RR^{nd\times d}$ of $\BD$ in~\eqref{def:model} with $\BU^{\top}\BU= \I_d.$
\State Compute $\PP(\BU_i)$ for all $1\leq i\leq n$ where $\BU_i$ is the $i$th $d\times d$ block of $\BU$.
\State Initialize $\BO^{0} = \PP_n(\BU)\in\RR^{nd\times d}.$  

\State $\BO^{t+1} = \PP_n( \BC\BO^{t})$, \quad $t=0,1,\cdots$

\State Stop when the iteration stabilizes.
\end{algorithmic}
\end{algorithm}

\begin{figure*}[htbp]
    \centering
    \includegraphics[width=\linewidth]{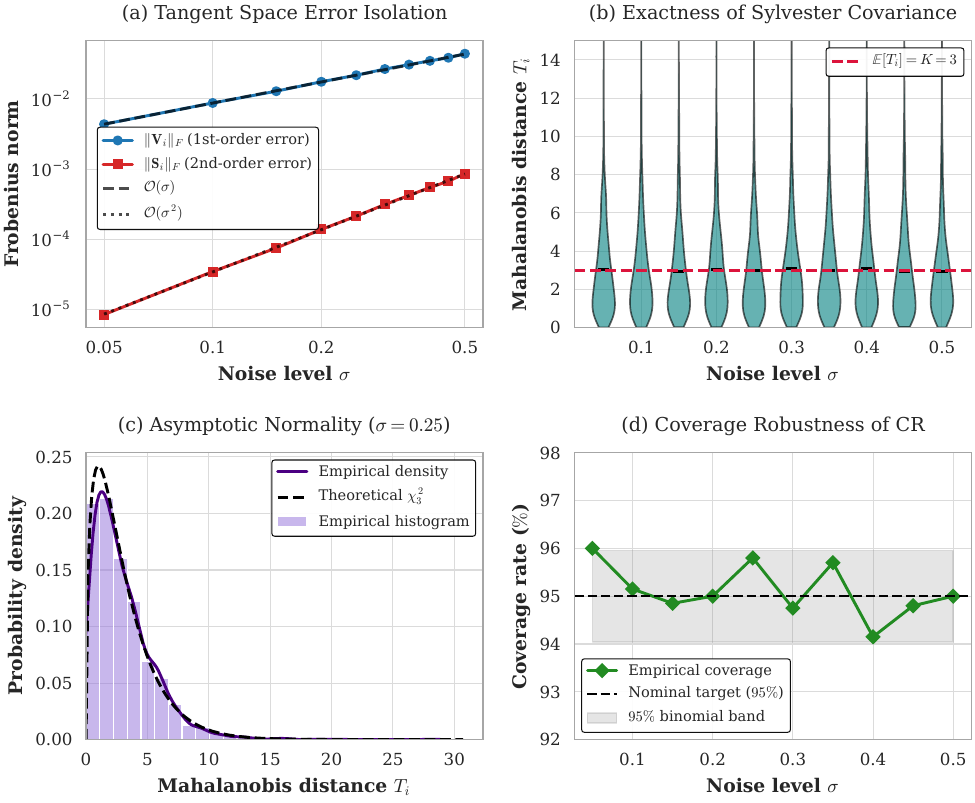}
    \caption{Comprehensive numerical validation of the statistical properties of the LS estimator. (a) Log-log plot confirming the structural decomposition of the manifold tangent space errors. (b) Violin plots demonstrating the exactness of the Sylvester covariance operator across varying noise levels ($\mathbb{E}[T_i] = K = 3$). (c) Empirical KDE versus the theoretical $\chi^2_3$ density at $\sigma=0.25$, visualizing asymptotic normality. (d) Empirical coverage rate anchored robustly at the $95\%$ nominal target, strictly bounded within the theoretical binomial confidence band.}
    \label{fig:four_panel}
\end{figure*}

\subsection{Tangent Space Geometric Constraint}
\label{ss: tangent space}

Our first experiment verifies the first-order geometric expansion established in Theorem~\ref{thm:main_corrected}. Specifically, we project the empirical estimation error $\boldsymbol{\Xi}_i := (\widehat{\BO}_i \BQ^\top)\BO_i^{\top} - \I_d$ onto the Lie algebra to explicitly isolate its skew-symmetric leading perturbation $\boldsymbol{\Xi}_i^{\text{skew}} := \frac{1}{2}(\boldsymbol{\Xi}_i - \boldsymbol{\Xi}_i^{\top})$ and the symmetric residual $\boldsymbol{\Xi}_i^{\text{sym}} := \frac{1}{2}(\boldsymbol{\Xi}_i + \boldsymbol{\Xi}_i^{\top})$.

Figure~\ref{fig:four_panel}(a) illustrates the evolution of their Frobenius norms across varying noise levels in a log-log scale. As theoretically predicted, the skew-symmetric leading term $\|\boldsymbol{\Xi}_i^{\text{skew}}\|_F$ exhibits a perfect linear growth proportional to $\sigma$, while the symmetric higher-order remainder $\|\boldsymbol{\Xi}_i^{\text{sym}}\|_F$ decays quadratically (proportional to $\sigma^2$). The rapid vanishing of the symmetric component at high SNR regimes empirically confirms that the dominant estimation error is strictly confined within the Lie algebra $\mathfrak{so}(d)$, validating the absence of any geometric structural loss.

\subsection{Statistical Exactness and Asymptotic Normality}
\label{ss: distributional_validation}

Next, we verify whether the isolated first-order skew-symmetric perturbation $\BV_i := \boldsymbol{\Xi}_i^{\text{skew}}$ strictly adheres to our derived statistical distribution. Since $\BV_i$ is asymptotically equivalent to the exact Riemannian Newton step, its vectorized form should be precisely governed by the Sylvester-based covariance matrix $\BSigma_v$ established in Proposition~\ref{prop:tildeV}. To empirically validate this, we compute the Mahalanobis distance $T_i := \VEC(\BV_i)^{\top} \BSigma_v^{-1} \VEC(\BV_i)$. If the analytical characterization perfectly matches the true error geometry of the LS estimator, standard multivariate statistics dictate that $T_i$ must follow a Chi-square distribution $\chi^2_K$ with $K=3$ degrees of freedom, yielding an expected mean of exactly $3$.

The validation results are presented in Figure~\ref{fig:four_panel}(b) and (c). In the violin plots (Figure~\ref{fig:four_panel}(b)), the empirical mean of $T_i$ anchors strictly at the theoretical expectation $K=3$ across all noise levels, demonstrating that our Sylvester formulation flawlessly neutralizes the geometric distortions that traditional isotropic methods fail to accommodate. This exactness is further reinforced by the density analysis in Figure~\ref{fig:four_panel}(c), where the empirical Kernel Density Estimation (KDE) at $\sigma=0.25$ tightly wraps around the theoretical $\chi^2_3$ Probability Density Function (PDF). The absence of systematic bias or heavy-tailed deviations provides conclusive evidence for the asymptotic normality of the estimation error, rigorously validating our second-order theoretical foundation.

\subsection{Coverage of the Confidence Region}
\label{ss: coverage rate}

Figure~\ref{fig:four_panel}(d) provides a rigorous statistical validation of our data-driven confidence region. The empirical coverage rate is evaluated across a broad spectrum of noise levels. The results demonstrate that the coverage remains robustly anchored at the 95\% nominal target, with all fluctuations staying well within the theoretical 95\% binomial confidence band. This highlights the reliability of our plug-in inference framework for practical GOPP applications, proving its statistical resilience even under significant anisotropic geometries.

\subsection{Validation on ModelNet40}
\label{ss:modelnet}

We further evaluate uncertainty calibration on CAD geometries from six ModelNet40~\citep{Wu2015ShapeNets} classes: Airplane, Car, Desk, Bottle, Chair, and Plant. Their shape condition numbers range from $1.097$ to $3.814$. For each object, we select $m=100$ points by farthest-point sampling, center the point cloud, and normalize its bounding sphere. We generate $n=50$ views using simulated rotations and additive Gaussian noise at $\sigma\in\{0.05,0.15,0.30\}$, with 1,000 independent Monte Carlo trials per setting. This semi-synthetic design evaluates the confidence regions on real object geometries with known rotation ground truth.

Across the 18 object--noise settings, the empirical mean of the Mahalanobis statistic ranges from $2.930$ to $3.152$, compared with the $\chi^2_3$ reference mean of $3$. The empirical coverage of nominal 95\% confidence regions ranges from $92.8\%$ to $96.3\%$. These results complement the synthetic experiments by examining the shape-dependent covariance on naturally occurring geometries, from the nearly isotropic Plant to the more anisotropic Airplane and Car. Table~\ref{tab:modelnet} in Appendix~\ref{app:real_data} reports the results for each object and noise level.

\section{Conclusion}
This paper fills a critical gap in the Generalized Orthogonal Procrustes Problem (GOPP) by establishing an exact statistical characterization of its global least squares (LS) estimator. Overcoming the isotropic limitations of prior works, we developed a more general statistical inference framework under orthogonal manifold constraints capable of systematically capturing complex, anisotropic geometric distortions. By rigorously mapping the estimation error onto the Lie algebra $\mathfrak{so}(d)$, we derived an exact second-order analytic expansion, which seamlessly facilitates the construction of fully computable, data-driven confidence regions. Our extensive numerical experiments on synthetic and ModelNet40 point clouds firmly validate this theory, confirming the strict tangent space geometric constraints, the exactness of the Sylvester covariance operator, and the robust nominal coverage of our confidence regions across varying noise levels. Future work could extend this uncertainty quantification framework to sub-Gaussian noise models or large-scale robust 3D registration tasks.

\begin{ack}
The author thanks Ziliang Samuel Zhong for helpful discussions and assistance.

The author received no third-party funding or support for this work and declares no competing interests.
\end{ack}

\bibliographystyle{plainnat}
\bibliography{references}

@article{Abbe2017,
  title={Community detection and stochastic block models: recent developments},
  author={Abbe, E.},
  journal={The Journal of Machine Learning Research},
  volume={18},
  number={1},
  pages={6446--6531},
  year={2017}
}

@article{Bandeira2017,
  title={Tightness of the maximum likelihood semidefinite relaxation for angular synchronization},
  author={Bandeira, A. S. and Boumal, N. and Singer, A.},
  journal={Mathematical Programming},
  volume={163},
  number={1-2},
  pages={145--167},
  year={2017}
}

@article{Bandeira2016,
  title={Approximating the little {G}rothendieck problem over the orthogonal and unitary groups},
  author={Bandeira, A. S. and Kennedy, C. and Singer, A.},
  journal={Mathematical Programming},
  volume={160},
  number={1},
  pages={433--475},
  year={2016}
}

@inproceedings{Bandeira2014,
  title={Multireference alignment using semidefinite programming},
  author={Bandeira, A. S. and Charikar, M. and Singer, A. and Zhu, A.},
  booktitle={Proceedings of the 5th Conference on Innovations in Theoretical Computer Science},
  pages={459--470},
  year={2014}
}

@inproceedings{Besl1992,
  title={Method for registration of {3D} shapes},
  author={Besl, P. J. and McKay, N. D.},
  booktitle={Sensor Fusion IV: Control Paradigms and Data Structures},
  volume={1611},
  pages={586--606},
  year={1992},
  organization={International Society for Optics and Photonics}
}

@article{Boumal2015,
  title={A {R}iemannian low-rank method for optimization over semidefinite matrices with block-diagonal constraints},
  author={Boumal, N.},
  journal={arXiv preprint arXiv:1506.00575},
  year={2015}
}

@article{Cai2017,
  title={Confidence intervals for high-dimensional linear regression: Minimax rates and adaptivity},
  author={Cai, T. T. and Guo, Z.},
  journal={The Annals of Statistics},
  volume={45},
  number={2},
  pages={615--646},
  year={2017}
}

@article{Chen2019,
  title={Inference and uncertainty quantification for noisy matrix completion},
  author={Chen, Y. and Fan, J. and Ma, C. and Yan, Y.},
  journal={Proceedings of the National Academy of Sciences},
  volume={116},
  number={46},
  pages={22931--22937},
  year={2019}
}

@article{Chaudhury2015,
  title={Global registration of multiple point clouds using semidefinite programming},
  author={Chaudhury, K. N. and Khoo, Y. and Singer, A.},
  journal={SIAM Journal on Optimization},
  volume={25},
  number={1},
  pages={468--501},
  year={2015}
}

@article{Gao2023,
  title={{Uncertainty quantification in the Bradley--Terry--Luce model}},
  author={Gao, C. and Shen, Y. and Zhang, A. Y.},
  journal={Information and Inference: A Journal of the IMA},
  volume={12},
  number={2},
  pages={1073--1140},
  year={2023}
}

@article{Goemans1995,
  title={Improved approximation algorithms for maximum cut and satisfiability problems using semidefinite programming},
  author={Goemans, M. X. and Williamson, D. P.},
  journal={Journal of the ACM (JACM)},
  volume={42},
  number={6},
  pages={1115--1145},
  year={1995}
}

@article{Gower1975,
  title={Generalized {P}rocrustes analysis},
  author={Gower, J. C.},
  journal={Psychometrika},
  volume={40},
  number={1},
  pages={33--51},
  year={1975}
}

@article{Javanmard2014,
  title={Confidence intervals and hypothesis testing for high-dimensional regression},
  author={Javanmard, A. and Montanari, A.},
  journal={The Journal of Machine Learning Research},
  volume={15},
  number={1},
  pages={2869--2909},
  year={2014}
}

@article{Jankova2015,
  title={Confidence intervals for high-dimensional inverse covariance estimation},
  author={Jankov{\'a}, J. and van de Geer, S.},
  journal={Electronic Journal of Statistics},
  volume={9},
  number={1},
  pages={1205--1229},
  year={2015}
}

@article{Khoo2016,
  title={Non-iterative rigid {2D/3D} point-set registration using semidefinite programming},
  author={Khoo, Y. and Kapoor, A.},
  journal={IEEE Transactions on Image Processing},
  volume={25},
  number={7},
  pages={2956--2970},
  year={2016}
}

@article{Ling2022,
  title={Improved performance guarantees for orthogonal group synchronization via generalized power method},
  author={Ling, S.},
  journal={SIAM Journal on Optimization},
  volume={32},
  number={2},
  pages={1018--1048},
  year={2022}
}

@article{Ling2023,
  title={Near-optimal bounds for generalized orthogonal procrustes problem via generalized power method},
  author={Ling, S.},
  journal={Applied and Computational Harmonic Analysis},
  volume={66},
  pages={62--100},
  year={2023}
}

@article{Ling2023b,
  title={Solving orthogonal group synchronization via convex and low-rank optimization: tightness and landscape analysis},
  author={Ling, S.},
  journal={Math. Program.},
  volume={200},
  pages={589--628},
  year={2023}
}

@article{Li2021,
  title={Weakly Convex Optimization over {Stiefel} Manifold Using {Riemannian} Subgradient-Type Methods},
  author={Li, Xiao and Chen, Shixiang and Deng, Zengde and Qu, Qing and Zhu, Zhihui and So, Anthony Man-Cho},
  journal={SIAM Journal on Optimization},
  volume={31},
  number={3},
  pages={1605--1634},
  year={2021},
  doi={10.1137/20M1321000}
}

@article{Liu2019,
  title={Quadratic optimization with orthogonality constraint: explicit {{\L}o}jasiewicz exponent and linear convergence of retraction-based line-search and stochastic variance-reduced gradient methods},
  author={Liu, H. and So, A. M.-C. and Wu, W.},
  journal={Mathematical Programming},
  volume={178},
  number={1},
  pages={215--262},
  year={2019}
}

@article{Maron2016,
  title={Point registration via efficient convex relaxation},
  author={Maron, H. and Dym, N. and Kezurer, I. and Kovalsky, S. and Lipman, Y.},
  journal={ACM Transactions on Graphics (TOG)},
  volume={35},
  number={4},
  pages={1--12},
  year={2016}
}

@inproceedings{Mitra2004,
  title={Registration of point cloud data from a geometric optimization perspective},
  author={Mitra, N. J. and Gelfand, N. and Pottmann, H. and Guibas, L.},
  booktitle={Proceedings of the 2004 Eurographics/ACM SIGGRAPH Symposium on Geometry Processing},
  pages={22--31},
  year={2004}
}

@inproceedings{Mei2017,
  title={{Solving SDPs for synchronization and MaxCut problems via the Grothendieck inequality}},
  author={Mei, S. and Misiakiewicz, T. and Montanari, A. and Oliveira, R. I.},
  booktitle={Conference on Learning Theory},
  pages={1476--1515},
  year={2017}
}

@article{Pumir2021,
  title={The generalized orthogonal {P}rocrustes problem in the high noise regime},
  author={Pumir, T. and Singer, A. and Boumal, N.},
  journal={Information and Inference: A Journal of the IMA},
  volume={10},
  number={4},
  pages={1383--1432},
  year={2021}
}

@article{Ren2015,
  title={Asymptotic normality and optimalities in estimation of large gaussian graphical models},
  author={Ren, Z. and Sun, T. and Zhang, C.-H. and Zhou, H. H.},
  journal={The Annals of Statistics},
  volume={43},
  number={3},
  pages={991--1026},
  year={2015}
}

@article{Singer2011,
  title={Angular synchronization by eigenvectors and semidefinite programming},
  author={Singer, A.},
  journal={Applied and Computational Harmonic Analysis},
  volume={30},
  number={1},
  pages={20--36},
  year={2011}
}

@inproceedings{Singer2018,
  title={Mathematics for cryo-electron microscopy},
  author={Singer, A.},
  booktitle={Proceedings of the International Congress of Mathematicians: Rio de Janeiro 2018},
  pages={3995--4014},
  year={2018},
  organization={World Scientific}
}

@article{So2011,
  title={Moment inequalities for sums of random matrices and their applications in optimization},
  author={So, A. M.-C.},
  journal={Mathematical Programming},
  volume={130},
  number={1},
  pages={125--151},
  year={2011}
}

@article{Stegmann2002,
  title={A brief introduction to statistical shape analysis},
  author={Stegmann, M. B. and Gomez, D. D.},
  journal={Informatics and Mathematical Modelling, Technical University of Denmark, DTU},
  volume={15},
  number={11},
  year={2002}
}

@article{Sur2019,
  title={A modern maximum-likelihood theory for high-dimensional logistic regression},
  author={Sur, P. and Cand{\`e}s, E. J.},
  journal={Proceedings of the National Academy of Sciences},
  volume={116},
  number={29},
  pages={14516--14525},
  year={2019}
}

@article{van2017,
  title={Uncertainty quantification for the horseshoe (with discussion)},
  author={van der Pas, S. and Szab{\'o}, B. and van der Vaart, A.},
  journal={Bayesian Analysis},
  volume={12},
  number={4},
  pages={1221--1274},
  year={2017}
}

@book{Vershynin2018,
  title={High-Dimensional Probability: An Introduction with Applications in Data Science},
  author={Vershynin, R.},
  year={2018},
  publisher={Cambridge University Press}
}

@book{Wainwright2019,
  title={High-Dimensional Statistics: A Non-Asymptotic Viewpoint},
  author={Wainwright, M. J.},
  volume={48},
  year={2019},
  publisher={Cambridge University Press}
}

@article{Wen2013,
  title={A feasible method for optimization with orthogonality constraints},
  author={Wen, Z. and Yin, W.},
  journal={Mathematical Programming},
  volume={142},
  number={1},
  pages={397--434},
  year={2013}
}

@article{Zhang2014,
  title={Confidence intervals for low dimensional parameters in high dimensional linear models},
  author={Zhang, C.-H. and Zhang, S. S.},
  journal={Journal of the Royal Statistical Society Series B: Statistical Methodology},
  volume={76},
  number={1},
  pages={217--242},
  year={2014}
}

@article{Zhong2024,
  title={Uncertainty quantification of spectral estimator and MLE for orthogonal group synchronization},
  author={Zhong, Z. S. and Ling, S.},
  journal={arXiv preprint arXiv:2408.05944},
  year={2024}
}

@inproceedings{Wu2015ShapeNets,
  author={Wu, Zhirong and Song, Shuran and Khosla, Aditya and Yu, Fisher and Zhang, Linguang and Tang, Xiaoou and Xiao, Jianxiong},
  title={{3D ShapeNets}: A Deep Representation for Volumetric Shapes},
  booktitle={Proceedings of the IEEE Conference on Computer Vision and Pattern Recognition (CVPR)},
  pages={1912--1920},
  year={2015}
}
\newpage

\appendix
\section{Missing Proofs}
\subsection{Riemannian gradient, Hessian and Newton Step}\label{s:riemann}
First, we will give a proof of Riemannian gradient and Hessian in (3.16) and (3.17) of the main paper, followed by \cite{Zhong2024}.

We will derive the Riemannian gradient and Hessian of functions of the form
\begin{equation}\label{eq:f_stiefel}
f(\BPhi) = \left \lag \BA, \BPhi \right \rag
\end{equation}
where $\BA \in \reals^{d \times p}$ is arbitrary and
\[
	\BPhi \in \St(d,p)=\{\BPhi \in \reals^{p\times d}: \BPhi\BPhi^{\top} = \BI_{d},~d\le p \}
\]
which is the Stiefel manifold.
Consider the optimization
\[
\min_{\BPhi\in\St(d,p)}~f(\BPhi)
\]
The global minimizer is given by $\widehat{\BPhi} = -(\BA\BA^{\top})^{-1/2}\BA$ if $\BA$ is full row rank and
$f(\widehat{\BPhi}) = - \|\BA\|_*$ 
where $\|\BA\|_*$ is the nuclear norm of $\BA.$
The following lemma gives the Riemannian gradient and Hessian of~\eqref{eq:f_stiefel} at $\BPhi \in \St(d,p)$.

\begin{lemma} \label{label: gradient and hessian}
The Riemannian gradient and the quadratic form associated to the Riemannian Hessian of~\eqref{eq:f_stiefel} at $\BPhi \in \St(d,p)$ are given by
\begin{align*}
\rgrad f(\BPhi) & = \BA - \frac{\BA\BPhi^{\top} + \BPhi\BA^{\top}}{2}\BPhi, \\
\Hess f(\BPhi) [\dot{\BPhi},\dot{\BPhi}] & = -\frac{1}{2} \lag\BA\BPhi^{\top} +\BPhi\BA^{\top}, \dot{\BPhi}\dot{\BPhi}^{\top} \rag,
\end{align*}
where $\dot{\BPhi}$ is an element in $T_{\BPhi}(\St(d,p))$.
\end{lemma}
\begin{proof}

Let $\Proj_{\BPhi}(\cdot)$ be the projection operator from the Euclidean space to the tangent space of $\St(d,p)$ at $\BPhi$, i.e., 
\[
T_{\BPhi}(\St(d,p)) : = \left \{ \dot{\BPhi} \in \reals^{d \times p} :\BPhi\dot{\BPhi}^{\top} + \dot{\BPhi}\BPhi^{\top} = 0 \right \}
\] 
and the projection is
\[
	\Proj_{\BPhi}(\BY) : = \BY - \frac{1}{2}(\BPhi\BY^{\top} + \BY\BPhi^{\top})\BPhi
\] 
for any $\BY\in\RR^{d\times p}.$
The Riemannian gradient is given by
\begin{equation} 
	\begin{aligned}
	\rgrad f(\BPhi ) = \Proj_{\BPhi}\lp\grad f(\BPhi )\rp = \Proj_{\BPhi}\lp \BA\rp = \BA - \frac{\BA\BPhi^{\top} + \BPhi\BA^{\top}}{2}\BPhi,
\end{aligned} 
\end{equation}
where $\nabla f(\BPhi) = \BA$ is the gradient of $f(\cdot)$ in the ambient space. We proceed to compute the Hessian of $f(\BPhi).$
The directional gradient of $\rgrad f(\BPhi )$ in the direction of $\dot{\BPhi}$ at $\BPhi$ is given by
\begin{align*}
&\text{D} \rgrad f(\BPhi )[\dot{\BPhi}] \\ : = &\lim_{t\rightarrow 0} \frac{1}{t} \left[\BA -  \frac{\BA(\BPhi+t\dot{\BPhi})^{\top} + (\BPhi+t\dot{\BPhi})\BA^{\top}}{2}(\BPhi+t\dot{\BPhi}) - \left( \BA -  \frac{\BA\BPhi^{\top} + \BPhi\BA^{\top}}{2}\BPhi\right) \right] \\
 = &\frac{1}{2} \lim_{t\rightarrow 0} \frac{1}{t} \left[ - (\BA(\BPhi+t\dot{\BPhi})^{\top} + (\BPhi+t\dot{\BPhi})\BA^{\top})(\BPhi+t\dot{\BPhi}) + \left( \BA\BPhi^{\top} + \BPhi\BA^{\top}\right)\BPhi \right] \\
 = &\frac{1}{2} \lim_{t\rightarrow 0} \frac{1}{t} \left[ - (\BA\BPhi^{\top} +\BPhi\BA^{\top} + t(\BA\dot{\BPhi}^{\top} + \dot{\BPhi}\BA^{\top}))(\BPhi+t\dot{\BPhi}) + \left( \BA\BPhi^{\top} + \BPhi\BA^{\top}\right)\BPhi \right] \\
 = &- \frac{\BA\BPhi^{\top} +\BPhi\BA^{\top}}{2}\dot{\BPhi} - \frac{1}{2}(\BA\dot{\BPhi}^{\top} + \dot{\BPhi}\BA^{\top}) \BPhi.
\end{align*}
Then the quadratic form associated to $\Hess f(\BPhi)$ is given by
\[
\Hess f(\BPhi) [\dot{\BPhi},\dot{\BPhi}]= \left \lag \text{D} \rgrad f(\BPhi )[\dot{\BPhi}], \dot{\BPhi}\right \rag = -\frac{1}{2} \lag\BA\BPhi^{\top} +\BPhi\BA^{\top}, \dot{\BPhi}\dot{\BPhi}^{\top} \rag
\]
where $\dot{\BPhi}$ is an element on the tangent space satisfying $\BPhi\dot{\BPhi}^{\top} + \dot{\BPhi}\BPhi^{\top} = 0.$
\end{proof}

In our analysis, we need to compute the Newton step at a given initial value $\BPhi_{0}.$ Now we will investigate the property of the one-step Newton iteration of $f(\BPhi)$ at $\BPhi_{0}\in \St(d,p)$.

\begin{definition}[Polar retraction]
For any full row rank matrix $\BY \in \reals^{d \times p}$, its projection onto the Stiefel manifold is given by
\[
\mathcal{P}(\BY) := (\BY\BY^{\top})^{-1/2}\BY.
\] 
For any $\BPhi_{0}\in \St(d,p)$ and any $\BV$ on the tangent space of $\St(d,p)$ at $\BPhi_0$, i.e., $\BV\BPhi_{0}^{\top} +\BPhi_{0}\BV^{\top}= 0$, then the corresponding retraction of $\BPhi_0 + \BV$ is given by
\begin{align}\label{eqn: polar retraction}
R_{\BPhi_0}(\BV) := \mathcal{P}(\BPhi_0 + \BV) = [(\BPhi_{0} + \BV)(\BPhi_{0} + \BV)^{\top}]^{-\frac{1}{2}}(\BPhi_{0} + \BV)  = (\I_d + \BV\BV^{\top})^{-\frac{1}{2}}(\BPhi_{0}+\BV)
\end{align}
where $\BPhi_0 + \BV$ is full row-rank and $\BPhi_0\BPhi_0^{\top} = \I_d.$
\end{definition}

Next, we will analyze the distance between the one-step Newton iteration and the global minimizer. Let $\widehat{\BPhi}$ be the global minimizer to $f$, and let $\widehat{\BV}$ be the corresponding tangent vector such that
\[
R_{\BPhi_0}(\widehat{\BV}) = \widehat{\BPhi} ~\Longleftrightarrow~
(\I_d + \widehat{\BV}\widehat{\BV}^{\top})^{-1/2}(\BPhi_{0}+\widehat{\BV}) = \widehat{\BPhi}.
\]
In particular, if $\widehat{\BPhi}$ is close to $\BPhi_{0}$, i.e., $\|\widehat{\BPhi} - \BPhi_0\| < 1$, then such a $\widehat{\BV}$ always exists. Moreover, the following lemmas will characterize the Lipschitz continuity of $R_{\BPhi_0}(\cdot)$ and its invertibility. 
\begin{lemma}[\cite{Liu2019,Li2021}] \label{lem:retraction}
	Let $R_{\BPhi_0}(\cdot)$ be the polar retraction defined in~\eqref{eqn: polar retraction} and $\|{\BV}\|_{F} \le 1$, then for any $\BY \in \St(d,p)$, we have 
	\[
	\|{R_{\BPhi_{0}}(\BV)-\BY}\|_{F} \le \|{\BPhi_{0}+\BV- \BY}\|_{F}.
	\]
\end{lemma}
We omit the proof here as it has been introduced in~\cite{Liu2019,Li2021}. The idea of why Lemma~\ref{lem:retraction} holds follows from the fact that ${\cal P}(\cdot)$ is essentially the projection  onto the unit ball of operator norm for any matrix with $\|\cdot\| > 1.$ Then
\[
\|{R_{\BPhi_{0}}(\BV)-\BY}\|_{F} = \|{\PP(\BPhi_0 + \BV) -\PP(\BY)}\|_{F}  \le \|{\BPhi_{0}+\BV- \BY}\|_{F}.
\]

\begin{lemma} \label{lemma: Lipschitz}
For any $\BV$ in $T_{\BPhi_0}(\St(d,p))$, it holds that
\[
\| R_{\BPhi_0}(\BV) - \BPhi_{0} \|_{F} \leq \|\BV\|_{F}.
\]
Suppose $\|\BPhi-\BPhi_{0}\| < 1$ for some $\BPhi\in\St(d,p)$, then $\BV = R_{\BPhi_{0}}^{-1}(\BPhi)$ exists such that $R_{\BPhi_0}(\BV) = \BPhi$. 
Moreover, if $\| \BPhi - \BPhi_{0} \| \leq 1/8,$ then
\[
\| \BV  \|_{F} \leq 2\|\BPhi - \BPhi_{0}\|.
\]
\end{lemma}
\begin{proof}[\bf Proof of Lemma~\ref{lemma: Lipschitz}]
Lemma~\ref{lem:retraction} implies
\begin{align*}
\| R_{\BPhi_0}(\BV) - \BPhi_{0} \|_F & = \| (\I_d + \BV\BV^{\top})^{-1/2} (\BPhi_{0} + \BV) - \BPhi_{0} \| \leq \|\BPhi_{0} + \BV - \BPhi_{0}\|_F = \|\BV\|_F
\end{align*}
for any $\BV$ on the tangent space.

Next, we will study whether the inverse $R_{\BPhi_0}^{-1}(\BPhi)$ exists for $\BPhi$ sufficiently close to $\BPhi_0$ and whether it is also locally Lipschitz w.r.t. $\BPhi\in\St(d,p)$. 

\noindent {\bf Existence of $R^{-1}_{\BPhi_0}(\cdot)$}. It is easy to see $R^{-1}_{\BPhi_0}(\BPhi_0) = 0$. 
For any $\BV \in T_{\BPhi_{0}}(\St(d,p))$, $\BY : = \BPhi_{0} + \BV$ satisfies
\begin{equation}\label{eq:Rinv}
\BY\BPhi_{0}^{\top} + \BPhi_{0}\BY^{\top} = 2\I,~~~
(\BY \BY^{\top})^{-1/2} \BY = \BPhi.
\end{equation}
We now show that~\eqref{eq:Rinv} has a solution in $\BY$ provided that $\|\BPhi - \BPhi_0\| < 1$.

Let $\BY$ be in the form of $\BY = \BSigma\BPhi$ with $\BSigma\succ 0$, and then it automatically satisfies the second equation in~\eqref{eq:Rinv}. Plugging it into the first constraint in~\eqref{eq:Rinv} gives 
\[
\BSigma\BPhi\BPhi_{0}^{\top} + \BPhi_{0}\BPhi^{\top}\BSigma = 2\I.
\]
The equation has an explicit solution for $\BSigma$ provided that the real part of every eigenvalue of $\BPhi\BPhi_{0}^{\top}$ is positive, i.e., 
\[
\BSigma = 2\int_0^{\infty} e^{-t\BPhi_{0}\BPhi^{\top}} e^{-t \BPhi\BPhi_{0}^{\top}}\diff t
\]
where the integral is finite if $\Re \lambda_i(\BPhi_0\BPhi^{\top}) > 0.$
It is straightforward to verify that $\BY = \BSigma\BPhi$ satisfies~\eqref{eq:Rinv}:
\begin{align*}
\BSigma\BPhi\BPhi_{0}^{\top} + \BPhi_{0}\BPhi^{\top}\BSigma  & = 2 \int_0^{\infty} \left[
e^{-t\BPhi_{0}\BPhi^{\top}} e^{-t \BPhi\BPhi_{0}^{\top}} \BPhi\BPhi_{0}^{\top} + \BPhi_{0}\BPhi^{\top}e^{-t\BPhi_{0}\BPhi^{\top}} e^{-t \BPhi\BPhi_{0}^{\top}}\right] \diff t \\
& = - 2 \int_0^{\infty} \diff [e^{-t \BPhi_{0}\BPhi^{\top}} e^{-t\BPhi\BPhi_{0}^{\top}}] = 2\I_d.
\end{align*}
It suffices to show that $\|\BPhi - \BPhi_0\| < 1$ ensures $\Re \lambda_i(\BPhi_0\BPhi^{\top}) > 0$.
Suppose $\|\BPhi - \BPhi_{0}\| \leq \delta$ for some $\delta < 1$, then
\[
\BPhi\BPhi_{0}^{\top} = \I + (\BPhi-\BPhi_{0})\BPhi_{0}^{\top}.
\]
Note that for any normalized eigenvector $\bu$ of $(\BPhi-\BPhi_{0})\BPhi_{0}^{\top}$ with corresponding eigenvalue $\lambda$, we have
\[
| \bu^* [(\BPhi-\BPhi_{0})\BPhi_{0}^{\top}] \bu| = |\lambda |\leq \|(\BPhi-\BPhi_{0})\BPhi_{0}^{\top}\|.
\]
As a result, if $\|\BPhi - \BPhi_{0}\| \leq \delta$, then all the eigenvalues of $\BPhi\BPhi_{0}^{\top}$ have their real parts at least $1-\delta$, which is of course positive for $\delta<1.$
\vskip0.25cm

\noindent{\bf Lipschitz continuity of $R^{-1}_{\BPhi_0}(\BPhi)$}.
Given the existence of the inverse mapping, we consider upper bounding $R_{\BPhi_0}^{-1}(\BPhi)$ via $\|\BPhi - \BPhi_0\|.$
Let $\BDelta := \BPhi-\BPhi_{0}$ and $\BV = R_{\BPhi_0}^{-1}(\BPhi_{0} + \BDelta)$, i.e.,
\[
(\I_d + \BV\BV^{\top})^{-1/2}(\BPhi_{0}+\BV) = \BPhi_{0}+\BDelta = \BPhi.
\]
Our goal is to control $\|\BV\|$ by $\|\BDelta\|.$
Let
\[
h(t) := (\I_d + t^2\BV\BV^{\top})^{-1/2}(\BPhi_{0}+t\BV)
\]
be a matrix-valued function. It derivative equals
\begin{align*}
h'(t) & = (\I_d + t^2\BV\BV^{\top})^{-1/2}\BV - t(\I_d + t^2\BV\BV^{\top})^{-3/2} \BV\BV^{\top}(\BPhi_{0}+t\BV).
\end{align*}
Then it holds that
\begin{align*}
\BDelta & = \int_0^t h'(s)\diff s  = \int_0^t \left[ (\I_d + s^2\BV\BV^{\top})^{-1/2}\BV - s(\I_d + s^2\BV\BV^{\top})^{-3/2} \BV\BV^{\top}(\BPhi_{0}+s\BV)  \right] \diff s.
\end{align*}

Multiplying both sides by $\BV^{\top}$ gives
\begin{align*}
\BDelta \BV^{\top}&  = \int_0^t \left[ (\I_d + s^2\BV\BV^{\top})^{-1/2}\BV\BV^{\top} - s(\I_d + s^2\BV\BV^{\top})^{-3/2} \BV\BV^{\top}(\BPhi_{0}+s\BV)\BV^{\top}  \right] \diff s
\end{align*}
and taking the Frobenius norm gives
\begin{align*}
&\|\BDelta\|\| \BV\|_{F} \\ \geq &\left\| \int_0^1 \left[ (\I_d + s^2\BV\BV^{\top})^{-1/2}\BV\BV^{\top} - s(\I_d + s^2\BV\BV^{\top})^{-3/2} \BV\BV^{\top}(\BPhi_{0}+s\BV)\BV^{\top}  \right] \diff s \right\|_{F} \\
 \geq &\left\| \int_0^1 (\I_d + s^2\BV\BV^{\top})^{-1/2}\BV\BV^{\top} \diff s \right\|_{F}- \left\| \int_0^1 s(\I_d + s^2\BV\BV^{\top})^{-3/2} \BV\BV^{\top}(\BPhi_{0}+s\BV)\BV^{\top}  \diff s \right\|_{F}  \\
 \geq &(1 + \|\BV\|_{F}^2)^{-1/2} \|\BV\|_{F}^2 - \int_0^1 s \diff s \cdot \|\BV\|_{F}^3 (\|\BV\|_{F} + 1) \\
 = &(1 + \|\BV\|_{F}^2)^{-1/2} \|\BV\|_{F}^2 -  \frac{1}{2}  \|\BV\|_{F}^3 (\|\BV\|_{F} + 1)
\end{align*}
where $\|\BV\|_{F} \leq 1$ is assumed. Therefore, we have
\[
(1 + \|\BV\|_{F}^2)^{-1/2} \|\BV\|_{F} -  \frac{1}{2}\|\BV\|_{F}^2(\|\BV\|_{F}+1) \leq \|\BDelta\|.
\]
Define the following function
\[
\ell(x) := \frac{x}{\sqrt{1+x^2}} - \frac{1}{2}x^2(x+1).
\]
We can see that $\ell(\|\BV\|_F) \leq \|\BDelta\|.$
For $0 \leq x \leq 1/4$, it holds
\begin{align*}
\ell'(x) & = \frac{1}{(1+x^2)^{3/2}} - \left(\frac{3x^2}{2} + x\right)  > \frac{1}{2},~~~~~~\ell(0) = 0.
\end{align*}
Therefore, we have $\|\BDelta\| \geq  \|\BV\|_{F}/2$ for $\|\BV\|_F \leq 1/4$ and thus $\|\BV\|_{F} \leq 2\|\BDelta\|$
for $\|\BDelta\| \leq 1/8$.
\end{proof}

\begin{lemma}
For the retraction, $R_{\BPhi_0}(t\BV)$ satisfies
\[
R_{\BPhi_0}(t\BV) = \BPhi_{0} + t\BV  - \frac{t^2}{2}\BV\BV^{\top}\BPhi_{0} - \frac{t^3}{2}\BV\BV^{\top}\BV + \BE
\]
where $\|\BE\| \leq t^4\|\BV\|^4 $ for $\|\BV\|_{F} \leq 1/4$ and $t\leq 1$.
Moreover, we have $g_V(t) = \lag \BA, R_{\BPhi_0}(t\BV)\rag$ satisfies
\begin{equation}\label{eq:gv_taylor}
g_V(t) := \lag \BA, R_{\BPhi_0}(t\BV)\rag  = \lag \BA, \BPhi_{0}\rag + t\lag \BA,\BV\rag - \frac{t^2}{2} \lag \BA\BPhi_{0}^{\top}, \BV\BV^{\top}\rag - \frac{t^3}{2}\lag \BA, \BV\BV^{\top}\BV\rag + E_V
\end{equation}
with residual  $|E_V| \leq t^4\|\BA\|\|\BV\|_{F}^4 $ for $\|\BV\|_{F}\leq 1/4$ and $t\leq 1.$
\end{lemma}

\begin{proof}
Consider $R_{\BPhi_0}(t\BV) = (\I + t^2\BV\BV^{\top})^{-1/2}(\BPhi_{0}+t\BV).$
Define $\BK(t) := (\I + t^2 \BV\BV^{\top})^{-1/2}$. Then it holds that
{
\begin{align*}
\BK'(t) & = -t(\I + t^2 \BV\BV^{\top})^{-3/2}\BV\BV^{\top}, \\
\BK''(t) & = -(\I + t^2 \BV\BV^{\top})^{-3/2}\BV\BV^{\top} + 3t^2 (\I + t^2\BV\BV^{\top})^{-5/2} (\BV\BV^{\top})^2, \\
\BK'''(t) 
& =  9t (\I + t^2\BV\BV^{\top})^{-5/2} (\BV\BV^{\top})^2 - 15t^3 (\I + t^2\BV\BV^{\top})^{-7/2}(\BV\BV^{\top})^3, \\
\BK^{(4)}(t) & = 9 (\I + t^2\BV\BV^{\top})^{-5/2} (\BV\BV^{\top})^2  - 90t^2 (\I + t^2\BV\BV^{\top})^{-7/2}(\BV\BV^{\top})^3 \\
& \qquad + 105t^4(\I + t^2\BV\BV^{\top})^{-9/2}(\BV\BV^{\top})^4.
\end{align*}}
The last term $\BK^{(4)}(t)$ satisfies
\[
-90t^2\|\BV\|^2(\BV\BV^{\top})^2 \preceq \BK^{(4)}(t) \preceq (9 + 105t^4\|\BV\|^4)(\BV\BV^{\top})^2
\]
where $\|(\I + t^2\BV\BV^{\top})^{-1/2}\| \leq 1$ for any $t.$

The Taylor approximation with the integral form of the remainder gives
\begin{align*}
\BK(t)  & = \I - \frac{\BV\BV^{\top} }{2}  t^2 + \frac{1}{6} \int_0^t \BK^{(4)}(s) s^3 \diff s
\end{align*}
and the remainder satisfies
\begin{align*}
 \int_0^t \BK^{(4)}(s) s^3 \diff s &\succeq -90\int_0^t s^5 \diff s \cdot \|\BV\|^2 (\BV\BV^{\top})^2 \succeq - 15 \|\BV\|^2 t^6(\BV\BV^{\top})^2, \\
 \int_0^t \BK^{(4)}(s) s^3 \diff s &\preceq \left( 9 \int_0^t s^3 \diff s+ 105 \|\BV\|^4 \int_0^t s^7\diff s\right) (\BV\BV^{\top})^2 \\& =\left( \frac{9 t^4}{4}  + \frac{105\|\BV\|^4t^8}{8} \right)(\BV\BV^{\top})^2.
\end{align*}
In particular, if $\|\BV\|_F \leq 1/4$, then
\[
-3t^4(\BV\BV^{\top})^2 \preceq \int_0^t \BK^{(4)}(s) s^3 \diff s  \preceq 3t^4(\BV\BV^{\top})^2,
\]
and thus
\[
-\frac{t^4(\BV\BV^{\top})^2}{2} \preceq \BK(t) - \I + \frac{t^2\BV\BV^{\top}}{2}   \preceq \frac{t^4(\BV\BV^{\top})^2}{2}.
\]

Then
\begin{align*}
R_{\BPhi_0}(t\BV) & : = (\I + t^2\BV\BV^{\top})^{-1/2}(\BPhi_{0}+ t\BV) = \BK(t) (\BPhi_0 + t\BV)\\
& = \left(\I - \frac{\BV\BV^{\top}}{2} t^2 \right) (\BPhi_{0}+ t\BV) +  \left(\BK(t) - \I + \frac{\BV\BV^{\top}}{2} t^2\right) (\BPhi_{0}+ t\BV) \\
& = \BPhi_{0} + t\BV - \frac{\BV\BV^{\top}\BPhi_{0}}{2} t^2 - \frac{\BV\BV^{\top} \BV}{2}t^3 + \underbrace{ \left(\BK(t) - \I +\frac{\BV\BV^{\top}}{2} t^2\right) (\BPhi_{0} + t\BV)}_{\BE}.
\end{align*}
The error term satisfies:
\begin{align*}
\left\| \BE \right\| & \leq 2\left\|\BK(t) - \I +\frac{\BV\BV^{\top}}{2} t^2 \right\|  = \frac{1}{3}\left\| \int_0^t \BK^{(4)}(s) s^3 \diff s \right\|  \leq t^4\|\BV\|^4.
\end{align*}

For $g_V(t)$, it holds
\[
g_{V}(t) = \left\lag \BA, \BPhi_{0} + t\BV - \frac{\BV\BV^{\top}\BPhi_{0}}{2} t^2 - \frac{\BV\BV^{\top} \BV}{2}t^3 \right\rag + \left\lag \BK(t) - \I + \frac{\BV\BV^{\top}}{2} t^2,\BA(\BPhi_{0} + t\BV)^{\top} \right\rag
\]
and the residual satisfies
\begin{align*}
\left| \left\lag \BK(t) - \I + \frac{\BV\BV^{\top}}{2} t^2,\BA(\BPhi_{0} + t\BV)^{\top} \right\rag \right| 
& \leq \| \BA (\BPhi_0 + t\BV)^{\top}\| \left\|  \BK(t) - \I+ \frac{t^2\BV\BV^{\top}}{2}\right\|_* \\
& \leq 2t^4\|\BA\| \cdot \frac{\|\BV\|_F^4}{2} = t^4\|\BA\|\|\BV\|_F^4.
\end{align*}
\end{proof}

The following proposition characterizes the one-step Newton iteration applied $f(\BPhi)$, and its distance to the global minimizer.

\begin{proposition}\label{prop:2nderror_sylvester}
Consider $f(\BPhi) = \lag \BA, \BPhi\rag$ where $\BPhi\in\St(d,p)$. Let $\BH = - \frac{1}{2} (\BA\BPhi_{0}^{\top} + \BPhi_{0}\BA^{\top}) \succ 0$ be the symmetric weight matrix. Define the restricted Hessian operator $\mathcal{H}_{\BPhi_0}: T_{\BPhi_0}(\St(d,p)) \mapsto T_{\BPhi_0}(\St(d,p))$ such that $\lag \mathcal{H}_{\BPhi_0}[\BV], \BV \rag = \lag \BH, \BV\BV^{\top} \rag$. The following statements hold:
\begin{enumerate}
\item The one-step Riemannian Newton iteration applied to $f(\BPhi)$ at $\BPhi_0$ is given by $\widetilde{\BPhi} = R_{\BPhi_0}(\widetilde{\BV}) = \PP(\BPhi_0+\widetilde{\BV})$, where $\widetilde{\BV} \in T_{\BPhi_0}(\St(d,p))$ is the unique exact solution to the continuous Sylvester equation on the tangent space:
\[
\mathcal{H}_{\BPhi_0}[\widetilde{\BV}] = - \grad f(\BPhi_0)
\]
which minimizes the local quadratic approximation of $\lag \BA, R_{\BPhi_0}(\BV)\rag$ on the manifold.
\item Let $\widehat{\BV}$ be the exact tangent vector in $T_{\BPhi_0}(\St(d,p))$ such that the global minimizer is exactly parameterized as $\widehat{\BPhi}=R_{\BPhi_0}(\widehat{\BV})$. Let $\mu_H := \min_{\BV \in T_{\BPhi_0}, \|\BV\|_F=1} \lag \mathcal{H}_{\BPhi_0}[\BV], \BV \rag > 0$ be the coercivity parameter of the Sylvester operator. Suppose $\max\{\|\widehat{\BV}\|_F, \|\widetilde{\BV}\|_F\} \leq \frac{1}{4}$, then the approximation residual is rigorously bounded by:
\[
\|\widehat{\BPhi} - \widetilde{\BPhi}\|_F \leq \|\widehat{\BV} - \widetilde{\BV}\|_F \leq \frac{3}{2} \left( \frac{\|\BA\|}{\mu_H} +  \sqrt{  \frac{\|\BA\|}{\mu_H}} \right) (\|\widehat{\BV}\|_F^2  + \|\widetilde{\BV}\|_F^2 ).
\]
\end{enumerate}
\end{proposition}

\begin{proof}[\bf Proof of Proposition~\ref{prop:2nderror_sylvester}]
The existence of $\widehat{\BV} \in T_{\BPhi_0}(\St(d,p))$ such that $\widehat{\BPhi} = R_{\BPhi_0}(\widehat{\BV})$ is geometrically guaranteed by Lemma~\ref{lemma: Lipschitz}, provided that $\|\widehat{\BPhi} - \BPhi_0\| < 1/8$. Moreover, it satisfies $\|\widehat{\BV}\|_F \leq 2\|\widehat{\BPhi} - \BPhi_0\| \leq 1/4$.
For the objective pullback $g_V(1)$ defined in Lemma~\ref{lem:retraction}, its second-order manifold approximation is given by:
\begin{align*}
\overline{g}_V(1) & = \lag \BA,\BPhi_{0}\rag  + \lag \BA,\BV\rag + \frac{1}{2} \lag \BH, \BV\BV^{\top} \rag \\
&  = \lag \BA,\BPhi_{0}\rag + \left\lag \grad f(\BPhi_0), \BV\right\rag + \frac{1}{2} \lag \mathcal{H}_{\BPhi_0}[\BV], \BV \rag 
\end{align*}
where $\BV$ is strictly confined to the tangent space, i.e., $\BPhi_{0}\BV^{\top} + \BV\BPhi_{0}^{\top} = 0$.

By definition, the exact Riemannian Newton step $\widetilde{\BV}$ is the unique minimizer of the strongly convex quadratic form $\overline{g}_V(1)$ strictly over the tangent space $T_{\BPhi_0}(\St(d,p))$, fully satisfying the Sylvester equation $\mathcal{H}_{\BPhi_0}[\widetilde{\BV}] = -\grad f(\BPhi_0)$ without any isotropic relaxations.

Following the expansion of $g_{V}(1)$, we have:
\begin{align*}
g_{V}(1) & = \overline{g}_{V}(1) - \frac{1}{2}\lag \BA, \BV\BV^{\top}\BV\rag+ E_V
\end{align*}
where $|E_V| \leq \|\BA\| \|\BV\|^4_F$. The global optimality of $\widehat{\BPhi}$, and correspondingly $\widehat{\BV}$, implies that $g_{\widehat{\BV}}(1) \leq g_{\widetilde{\BV}}(1)$. Thus:
\begin{equation}\label{eq:gvv_sylvester}
\overline{g}_{\widehat{\BV}}(1) - \frac{1}{2}\lag \BA, \widehat{\BV}\widehat{\BV}^{\top}\widehat{\BV}\rag + E_{\widehat{\BV}} \leq \overline{g}_{\widetilde{\BV}}(1) - \frac{1}{2}\lag \BA, \widetilde{\BV}\widetilde{\BV}^{\top}\widetilde{\BV}\rag + E_{\widetilde{\BV}}.
\end{equation}

By expanding the difference of the quadratic forms around the Newton step $\widetilde{\BV}$, we exploit the exact manifold optimality condition $\mathcal{H}_{\BPhi_0}[\widetilde{\BV}] = - \grad f(\BPhi_0)$:
\begin{align*}
\overline{g}_{\widehat{\BV}}(1) - \overline{g}_{\widetilde{\BV}}(1) & = \frac{1}{2} \lag \mathcal{H}_{\BPhi_0}[\widehat{\BV}], \widehat{\BV}\rag - \frac{1}{2} \lag \mathcal{H}_{\BPhi_0}[\widetilde{\BV}], \widetilde{\BV}\rag + \lag \grad f(\BPhi_0), \widehat{\BV} - \widetilde{\BV}\rag \\
& = \frac{1}{2} \lag \mathcal{H}_{\BPhi_0}[\widehat{\BV} - \widetilde{\BV}], \widehat{\BV} - \widetilde{\BV}\rag \\
& \ge \frac{\mu_H}{2} \|\widehat{\BV} - \widetilde{\BV}\|_F^2.
\end{align*}

Substituting this strict lower bound back into~\eqref{eq:gvv_sylvester} yields:
\begin{align*}
\mu_H \|\widehat{\BV}-\widetilde{\BV}\|_F^2 & \leq 2(\overline{g}_{\widehat{\BV}}(1) - \overline{g}_{\widetilde{\BV}}(1)) \\
 & \leq \lag \BA, \widehat{\BV}\widehat{\BV}^{\top}\widehat{\BV} -\widetilde{\BV}\widetilde{\BV}^{\top}\widetilde{\BV} \rag+ 2(E_{\widetilde{\BV}} - E_{\widehat{\BV}}) \\
 & \leq \|\BA\|\left( \|\widehat{\BV}\|_F^2 + \|\widehat{\BV}\|_F\|\widetilde{\BV}\|_F + \|\widetilde{\BV}\|_F^2\right) \|\widehat{\BV} - \widetilde{\BV}\|_F + 2\| \BA \| (\|\widehat{\BV}\|_F^4 + \|\widetilde{\BV}\|_F^4).
\end{align*}

Solving this quadratic inequality for $\|\widehat{\BV} - \widetilde{\BV}\|_F$ leads to the final residual bound:
\begin{align*}
\|\widehat{\BV} - \widetilde{\BV}\|_F 
& \leq \frac{\|\BA\|}{\mu_H}\left( \|\widehat{\BV}\|_F^2 + \|\widehat{\BV}\|_F\|\widetilde{\BV}\|_F + \|\widetilde{\BV}\|_F^2\right) + \sqrt{ \frac{2\|\BA\|}{\mu_H} (\|\widehat{\BV}\|_F^4 + \|\widetilde{\BV}\|_F^4)} \\
& \leq \frac{3}{2}\left( \frac{\|\BA\|}{\mu_H} +  \sqrt{  \frac{\|\BA\|}{\mu_H}} \right) (\|\widehat{\BV}\|_F^2  + \|\widetilde{\BV}\|_F^2 )
\end{align*}
which rigorously completes the proof without invoking any matrix inversion that violates the Lie group constraints.
\end{proof}

\subsection{Proof of Theorem 3.1}

In this section, we present the detailed proof of Theorem 3.1, including the exact analytical derivations for Proposition 3.2, Proposition 3.3, and Lemma 3.4 in the main paper. 

Before moving to the core proof, we must collect a fundamental statistical guarantee regarding the landscape of the generalized orthogonal Procrustes problem. Under the conditions of Theorem 3.1, the statistical properties of the global Least Squares (LS) estimator are entirely determined by the objective geometry, independent of the solving algorithm. According to the landscape analysis of the GOPP global minimizer in prior works (e.g., Ling, 2023), the global LS estimator $\widehat{\BO}\in \Od(d)^{\otimes n}$ satisfies with probability at least $1-O(n^{-\gamma+2})$ that:
\begin{align}\label{error}
\nonumber\min_{\BQ\in\Od(d)}\max_{1\leq i\leq n} \| \widehat\BO_i - \BO_i\BQ \|_F
\lesssim \frac{\kappa^2}{\|\BA\|}  \cdot \frac{\sigma \sqrt{d}(\sqrt{nd} + \sqrt{m} + \sqrt{2\gamma n\log n})}{\sqrt{n}}=\kappa\sqrt{d}\SNR^{-1}, \\
\min_{\BQ\in\Od(d)} \| \widehat\BO - \BO\BQ \|_F
\lesssim \frac{\kappa^2}{\|\BA\|}  \cdot \sigma \sqrt{d}(\sqrt{nd} + \sqrt{m} + \sqrt{2\gamma n\log n}).
\end{align}
where $\BW_i$ is the $i$-th block column of the additive Gaussian noise $\BW$, bounded uniformly by $\|{\BW}|\ \lesssim \sqrt{nd} + \sqrt{m} + \sqrt{2\gamma n\log n}$ with probability at least $1-O(n^{-\gamma+2})$. 

Throughout our subsequent derivations, we assume the optimal global alignment is $\BQ= \PP(\BO^{\top}\widehat{\BO})=\I_d$ without loss of generality. As discussed in Section 3.3 of the main paper, we consider the exact local objective function centered at the ground truth:
\begin{align}\label{func:obj}
f(\BPhi):=-\sum_{j=1}^n\lag\BA_i\BA_j^{\top}\widehat\BO_j^{\top},\BPhi\rag,\quad\BPhi\in\Od(d).
\end{align}
The exact Riemannian gradient and Hessian of~\eqref{func:obj} evaluated at the ground truth $\BO_i$ define the abstract Newton equation $\Hess f(\BO_i)[\widetilde{\BV}_i] = -\grad f(\BO_i)$ strictly on the tangent space $T_{\BO_i}(\Od(d))$. 

To strictly preserve the Lie group geometry, this manifold equation translates to the following continuous Sylvester equation in the ambient space:
\begin{align} \label{eq: exact_sylvester_ambient}
 \BH_i \widetilde{\BV}_i + \widetilde{\BV}_i (\BO_i^\top \BH_i \BO_i) = \sum_{j=1}^n\left(\BA_i \BA_j^{\top} \widehat{\BO}_j \BO_{i}^{\top}-\BO_{i}  \widehat{\BO}_j^{\top}\BA_j\BA_i^{\top}\right)\BO_i
\end{align}
where the symmetric weight matrix $\BH_i$ associated with the Riemannian Hessian is:
\begin{align}
 \BH_i:= & \frac{1}{2}\sum_{j=1}^n\left(\BA_i \BA_j^{\top} \widehat{\BO}_j \BO_{i}^{\top}+\BO_{i}\widehat{\BO}_j^{\top}\BA_j\BA_i^{\top}\right).\label{eq:Hess-appendix}
\end{align}

We first recall two essential supporting lemmas regarding the geometric projection and the empirical concentration of the symmetric weight matrix $\BH_i$.

\begin{lemma}\label{lem:zs}
For any $\BS$ satisfying $\BS^{\top}\BS = n\BI_{d}$, it holds that
\[
\|\BZ^{\top}\BS - n\BQ\|_F \le  \frac{1}{2}\|\BS - \BZ\BQ\|_F^2
\]
where $\BQ = \PP(\BZ^{\top}\BS)$ is the polar retraction of $\BZ^{\top}\BS.$
\end{lemma}
\begin{proof}[\bf Proof of Lemma~\ref{lem:zs}]
Note that
\begin{align*}
\| \BZ^{\top}\BS - n\BQ \|_F^2  &= \|\BZ^{\top}\BS\|_F^2 -2n\|\BZ^{\top}\BS\|_* + n^2 d 
  = \sum_{i=1}^d (n - \sigma_i(\BZ^{\top}\BS))^2 \\&\leq (nd - \|\BZ^{\top}\BS\|_*)^2 \leq \frac{1}{4} \|\BS - \BZ\BQ\|_F^4
\end{align*}
where
$\|\BS - \BZ\BQ\|_F^2 = 2nd - 2\|\BZ^{\top}\BS\|_*$ and $\sigma_i(\BZ^{\top}\BS)\leq n.$
\end{proof}

\begin{lemma}\label{lem:Hessian}
Under the conditions of Theorem 3.1 in main paper, $\BH_i$ defined in ~\eqref{eq:Hess-appendix} satisfies with probability at least $1-O(n^{-\gamma+2})$ that
\begin{align}
 \|\BH_{i}-n\BO_i\BA\BA^{\top}\BO_i^{\top}\|_{F} \lesssim n \sqrt{d}\SNR^{-1}\|\BA\|_{F}\sigma_{\min}(\BA), \quad \text{for } 1\leq i\leq n.
\end{align}
\end{lemma}
\begin{proof}[\bf Proof of Lemma~\ref{lem:Hessian}]
By definition, we have 
\begin{align*}
 \BH_i&= \frac{1}{2}\sum_{j=1}^n\left(\BA_i \BA_j^{\top} \widehat{\BO}_j \BO_{i}^{\top}+\BO_{i}\widehat{\BO}_j^{\top}\BA_j\BA_i^{\top}\right)\\
 &=\frac{1}{2}\left(\BA_i\BD^{\top}\widehat\BO\BO_i^{\top}+\BO_i\widehat\BO^{\top}\BD\BA_i^{\top} \right)\\
 &=\frac{1}{2}\Bigl(
   \BA_i\BA^\top\BO^\top\widehat\BO\BO_i^\top + \BO_i\widehat\BO^\top\BO\BA\BA_i^\top \Bigr) + \frac{1}{2} \sigma \Bigl( \BA_i\BW^\top\widehat\BO\BO_i^\top +  \BO_i\widehat\BO^\top\BW\BA_i^\top \Bigr ).
\end{align*}
Expanding the generative model $\BA_i = \BO_i\BA + \sigma\BW_i$, we obtain the decoupled formulation:
\begin{align*}
\BH_i &=\BT_1+\BT_2+\BT_3+\BT_4+n\BO_i\BA\BA^{\top}\BO_i^{\top}\\
\BT_1&=\frac{1}{2}\BO_i\left(\BA\BA^{\top}\left(\BO^{\top}\widehat\BO-n\BI_d\right)+\left(\widehat\BO^{\top}\BO-n\BI_d\right)\BA\BA^{\top}\right)\BO_i^{\top}\\
\BT_2&=\frac12\,\sigma\Bigl(\BW_i\,\BA^\top\BO^\top\widehat\BO\,\BO_i^\top
\;+\;\BO_i\,\widehat\BO^\top\BO\,\BA\,\BW_i^\top
\Bigr)\\
\BT_3&=\frac12\,\sigma\Bigl(
\BO_i\BA\,\BW^\top\widehat\BO\,\BO_i^\top
\;+\;\BO_i\,\widehat\BO^\top\BW\,\BA^\top\,\BO_i^\top
\Bigr)\\
\BT_4&=\frac12\,\sigma^2\Bigl(
\BW_i\,\BW^\top\widehat\BO\,\BO_i^\top
\;+\;\BO_i\,\widehat\BO^\top\BW\,\BW_i^\top
\Bigr)\\\
\end{align*}
where $\BW_i$ is the $i$-th block column of $\BW$ and we set $\BI_d=\PP(\BO^\top\widehat\BO)$.
Using Lemma~\ref{lem:zs} and~\eqref{error} gives
\begin{equation}\label{error:OtopOopt}
\|\BO^{\top}\widehat\BO-n\BI_d\|_F\le\frac{1}{2}\|\widehat\BO - \BO\|_F^2\lesssim n\left(\kappa \sqrt{d}\SNR^{-1}\right)^2
\end{equation}
Therefore, bounded by the error rates, we have
\begin{align*}
\|\BT_1\|_{F}\lesssim&\|\BA\|^2 n\left(\kappa \sqrt{d}\SNR^{-1}\right)^2\\
\|\BT_2+\BT_3+\BT_4\|_{F}\lesssim&n \sqrt{d}\SNR^{-1}\|\BA\|_{F}\sigma_{\min}(\BA)
\end{align*}
and thus
\begin{align*}
 \|\BH_{i}-n\BO_i\BA\BA^{\top}\BO_i^{\top}\|_{F} =\|\BT_1+\BT_2+\BT_3+\BT_4\|_{F}\lesssim n \sqrt{d}\SNR^{-1}\|\BA\|_{F}\sigma_{\min}(\BA)
\end{align*}
\end{proof}

\subsubsection{Proof of Proposition 3.2 in main paper}
To correctly preserve the Lie algebra constraints, we must algebraically solve the continuous Sylvester equation evaluated asymptotically.

\begin{proof}[\bf Proof of Proposition 3.2 in main paper]
Based on the exact ambient Newton equation \eqref{eq: exact_sylvester_ambient}, we define the right-hand side (the negated Riemannian gradient embedded in the ambient space) as $\BGamma_i$:
\begin{align*}
\BGamma_i := \sum_{j=1}^{n}\left( \BA_i \BA_j^{\top} \widehat\BO_j\BO_{i}^{\top} -\BO_{i}\widehat\BO_{j}^{\top}\BA_j\BA_{i}^{\top}\right)\BO_{i}.
\end{align*}
By substituting the signal model $\BA_j = \BO_j\BA+\sigma\BW_j$, the two first-order noise contributions are
\[
 \sigma\BO_i\left((n-1)\BOmega_i-\sum_{j\ne i}\BOmega_j\right)
 =n\sigma\BO_i(\BOmega_i-\overline{\BOmega}).
\]
Under the optimal alignment $\BQ=\I_d$, Lemma~\ref{lem:zs} gives $\|\BO^\top\widehat{\BO}-n\I_d\|_F\le\frac12\|\widehat{\BO}-\BO\|_F^2$. Thus the signal-only contribution involving this difference is included in the residual. Expanding as in the proof of Lemma~\ref{lem:Hessian} yields:
\begin{align} \label{eq: gamma_expansion}
    \BGamma_i = n\sigma\BO_i(\BOmega_i-\overline{\BOmega}) + \BE_{\Gamma}
\end{align}
where the higher-order residual $\BE_{\Gamma}$ encompasses the cross-noise terms and the quadratic estimation errors from $\widehat{\BO}_j$, bounded by $\|\BE_{\Gamma}\|_F \lesssim n\|\BA\|^2 (\kappa \sqrt{d}\SNR^{-1})^2$.

Simultaneously, leveraging Lemma~\ref{lem:Hessian}, the symmetric weight matrix rigorously converges to its deterministic counterpart: $\BH_i = n \BO_i \BA \BA^\top \BO_i^\top + \BE_H$, with $\|\BE_H\|_F \lesssim n \|\BA\|^2 (\kappa \sqrt{d}\SNR^{-1})$.

Substituting these asymptotic expansions back into the exact Sylvester equation \eqref{eq: exact_sylvester_ambient}, we obtain:
\begin{align*}
    \left(n \BO_i \BA \BA^\top \BO_i^\top \right) \widetilde{\BV}_i + \widetilde{\BV}_i \left( n \BA\BA^\top \right) = n\sigma\BO_i(\BOmega_i-\overline{\BOmega}) + \BE_{\text{Sylv}},
\end{align*}
where the aggregated residual bounded by the spectral properties is $\BE_{\text{Sylv}} \lesssim n\|\BA\|^2 (\kappa \sqrt{d}\SNR^{-1})^2$.

To isolate the Newton step $\widetilde{\BV}_i$, we apply the vectorization operator $\VEC(\cdot)$, utilizing the fundamental Kronecker identity $\VEC(\BA\BB\BC) = (\BC^\top \otimes \BA)\VEC(\BB)$. Right-multiplying by $\BQ^\top = \I_d$ for general alignment representation, the vectorized Sylvester equation strictly algebraically decoupled as:
\begin{align*}
    n \Big( \I_d \otimes (\BO_i \BA\BA^\top \BO_i^\top) + (\BA\BA^\top) \otimes \I_d \Big) \VEC(\widetilde{\BV}_i) &= n\sigma\VEC\Big(\BO_i(\BOmega_i-\overline{\BOmega})\Big) \\&+ \mathcal{O}((\kappa \sqrt{d}\SNR^{-1})^2).
\end{align*}

Exploiting the orthogonal invariance of the Kronecker product, we extract $\BO_i$ outside the inverse operator, culminating in the exact, non-isotropic representation of the Newton step:
\begin{align*}
    \VEC(\widetilde{\BV}_i) &=\sigma (\I_d \otimes \BO_i) \Big( \I_d \otimes (\BA\BA^\top) + (\BA\BA^\top) \otimes \I_d \Big)^{-1} \VEC\Big(\BOmega_i-\overline{\BOmega}\Big) \\&+ \mathcal{O}((\kappa \sqrt{d}\SNR^{-1})^2).
\end{align*}
Taking the Frobenius norm, the centered Gaussian score $\BOmega_i-\overline{\BOmega}$ dictates that $\|\widetilde{\BV}_i\|_F \lesssim \frac{\sigma}{\sigma_{\min}(\BA)} \lesssim \kappa \sqrt{d}\SNR^{-1}$, rigorously establishing the claims in Proposition 3.2.
\end{proof}

\subsubsection{Proof of Proposition 3.3 in main paper}
To bound the approximation distance, we exploit the coercivity of the Sylvester operator established in Proposition \ref{prop:2nderror_sylvester}.

\begin{proof}[\bf Proof of Proposition 3.3 in main paper]
Let $\widehat{\BV}_i$ and $\widetilde{\BV}_{i}$ be two exact tangent vectors in $\mathfrak{so}(d)$ at $\BO_i$ such that 
\[
R_{\BO_i}(\widehat{\BV}_i) = \widehat{\BO}_i, \quad R_{\BO_i}(\widetilde{\BV}_i) = \widetilde{\BO}_i.
\]
The existence of $\widehat{\BV}_i$ is guaranteed since $\|\widehat{\BO}_i - \BO_i\| < 1$. Utilizing the Lipschitz continuity of the polar retraction, we immediately secure the bound on the global optimizer's projection:
\begin{align} \label{eqn: F_norm of V_hat}
	\|{\widehat{\BV}_{i}}\|_{F} \le 2 \|{\widehat{\BO}_{i} - \BO_{i}}\|_{F} \lesssim \kappa \sqrt{d}\SNR^{-1}.
\end{align}

We now invoke the fundamental geometric bound from Proposition \ref{prop:2nderror_sylvester}:
\begin{align} \label{eqn: lemma311main}
	\|\widehat{\BO}_{i} - \widetilde{\BO}_{i}\|_F 
	\leq \|\widehat{\BV}_{i} - \widetilde{\BV}_{i}\|_F
	\leq \frac{3}{2} \left( \frac{\|-\grad f(\BO_i)\|}{\mu_H} +  \sqrt{  \frac{\|-\grad f(\BO_i)\|}{\mu_H}} \right) (\|\widehat{\BV}_i\|_F^2  + \|\widetilde{\BV}_i\|_F^2 ).
\end{align}
We proceed to bound the operator norm of the gradient and the coercivity parameter $\mu_H$. For the gradient:
\begin{equation}\label{eqn: spectral norm of A}
\begin{aligned}
	\|{-\grad f(\BO_i)}\| &\le \|{-\sum_{j=1}^n \BA_i\BA_j^{\top} \widehat{\BO}_j} \|
	\\&\le \|{ \BO_{i}\BA\BA^{\top}\BO^\top\widehat{\BO}}\| + \sigma\|{(\BW_i\BA^{\top}\BO^\top+\BO_{i}\BA\BW^{\top}+\sigma\BW_i\BW^{\top})\widehat{\BO}}\|_{F} \\
    &\lesssim n \|\BA\|^2+ n \sqrt{d}\SNR^{-1}\|\BA\|_{F}\sigma_{\min}(\BA)\lesssim n\|\BA\|^2.
\end{aligned}	
\end{equation}

Crucially, the coercivity parameter $\mu_H$ governs the minimum curvature strictly evaluated on the tangent space. For any unit norm $\BV \in T_{\BO_i}(\Od(d))$, observing that $\BO_i^\top \BV$ is skew-symmetric, we apply Lemma \ref{lem:Hessian}:
\begin{align*}
    \lag \mathcal{H}_{\BO_i}[\BV], \BV \rag &= \lag \BH_i, \BV\BV^\top \rag \approx n \lag \BO_i \BA \BA^\top \BO_i^\top, \BV \BV^\top \rag = n \lag \BA\BA^\top, (\BO_i^\top \BV)(\BO_i^\top \BV)^\top \rag \\&\ge n \sigma_{\min}(\BA)^2 \|\BV\|_F^2.
\end{align*}
Incorporating the approximation error, we establish the strict positive lower bound $\mu_H \ge n \sigma_{\min}(\BA)^2 (1 - c\sqrt{d}\SNR^{-1})$ for some constant $c>0$.

Consequently, the ratio is bounded uniformly:
\[
 \frac{\|-\grad f(\BO_i)\|}{\mu_H} \lesssim \frac{n\|\BA\|^2}{n\sigma_{\min}(\BA)^2} = \kappa^2.
\]
Substituting this ratio alongside the bounds $\|\widehat{\BV}_i\|_F \lesssim \kappa \sqrt{d}\SNR^{-1}$ and $\|\widetilde{\BV}_i\|_F \lesssim \kappa \sqrt{d}\SNR^{-1}$ into \eqref{eqn: lemma311main}, we conclude:
\[
\|\widehat{\BO}_{i} - \widetilde{\BO}_{i}\|_F \leq \|\widehat{\BV}_{i} - \widetilde{\BV}_{i}\|_F \lesssim \kappa^2 \left( (\kappa \sqrt{d}\SNR^{-1})^2 + (\kappa \sqrt{d}\SNR^{-1})^2 \right) \lesssim \left(\kappa^2 \sqrt{d}\SNR^{-1}\right)^2,
\]
which rigorously finalizes the proof for Proposition 3.3 while honoring the manifold geometry.
\end{proof}

\subsection{Proof of Theorem 3.2}

This section is dedicated to the rigorous proof of Theorem 3.2 in the main paper. Unlike traditional isotropic bounds that rely on loose Frobenius norm inequalities, our framework constructs an exact anisotropic confidence ellipsoid on the Lie algebra. To mathematically justify this data-driven region, we first establish the asymptotic consistency of the plug-in estimators $\widehat{\BA}$ and $\widehat{\sigma}^2$, and subsequently employ Slutsky's Theorem to complete the derivation.

\subsubsection{Derivation of the Exact Covariance Structure \texorpdfstring{$\BSigma_v$}{Sigma\_v}}
\label{ss: covariance_derivation}

To construct the confidence region, we must first establish the exact theoretical covariance matrix of the estimation error on the Lie algebra. According to the first-order expansion in Proposition 3.2, the Riemannian Newton step pulled back to the identity tangent space, $\BV_i := \BO_i^\top \widetilde{\BV}_i$, is governed by the vectorized Sylvester equation:
\begin{align}\label{eq: vec_sylvester_pullback}
    \VEC(\BV_i) = \sigma \boldsymbol{\mathcal{H}}^{-1} \VEC(\BOmega_i-\overline{\BOmega})
\end{align}
where $\boldsymbol{\mathcal{H}} := \I_d \otimes (\BA\BA^\top) + (\BA\BA^\top) \otimes \I_d$ is the inverse Sylvester operator, and $\BOmega_i := \BO_i^\top \BW_i \BA^\top - \BA \BW_i^\top \BO_i$ is the skew-symmetric noise core, with $\overline{\BOmega}=n^{-1}\sum_{j=1}^n\BOmega_j$.

To derive the covariance of $\VEC(\BV_i)$, we first determine the covariance of the noise core $\VEC(\BOmega_i)$. Let us define the asymmetric noise matrix $\BX_i := \BO_i^\top \BW_i \BA^\top$. Utilizing the fundamental Kronecker identity $\VEC(\BA\BB\BC) = (\BC^\top \otimes \BA)\VEC(\BB)$, we have:
\[
    \VEC(\BX_i) = (\BA \otimes \BO_i^\top) \VEC(\BW_i).
\]
Since the additive noise $\BW_i$ consists of i.i.d. standard Gaussian entries, its covariance is strictly the identity matrix: $\Cov(\VEC(\BW_i)) = \I_{md}$. Therefore, the covariance of $\VEC(\BX_i)$ is evaluated as:
\begin{align*}
    \Cov(\VEC(\BX_i)) &= (\BA \otimes \BO_i^\top) \Cov(\VEC(\BW_i)) (\BA \otimes \BO_i^\top)^\top \\
    &= (\BA \otimes \BO_i^\top) \I_{md} (\BA^\top \otimes \BO_i) \\
    &= (\BA\BA^\top) \otimes (\BO_i^\top \BO_i) = (\BA\BA^\top) \otimes \I_d.
\end{align*}

Next, observe that the noise core is exactly the skew-symmetric projection of $\BX_i$, i.e., $\BOmega_i = \BX_i - \BX_i^\top$. Utilizing the standard commutation matrix $\BK_{dd} \in \reals^{d^2 \times d^2}$ (which perfectly maps $\VEC(\BX_i)$ to $\VEC(\BX_i^\top)$), we vectorize $\BOmega_i$:
\[
    \VEC(\BOmega_i) = (\I_{d^2} - \BK_{dd}) \VEC(\BX_i).
\]
Consequently, the covariance of the noise core, denoted as $\BSigma_\omega$, is exactly formulated as:
\begin{align*}
    \BSigma_\omega := \Cov(\VEC(\BOmega_i)) &= (\I_{d^2} - \BK_{dd}) \Cov(\VEC(\BX_i)) (\I_{d^2} - \BK_{dd})^\top \\
    &= (\I_{d^2} - \BK_{dd}) \big( (\BA\BA^\top) \otimes \I_d \big) (\I_{d^2} - \BK_{dd}).
\end{align*}
Note that we drop the transpose on the rightmost term since $\I_{d^2} - \BK_{dd}$ is fundamentally symmetric.
Since the noise cores $\BOmega_1,\ldots,\BOmega_n$ are independent and have common covariance $\BSigma_\omega$, the centered score has covariance
\[
 \Cov\!\left(\VEC(\BOmega_i-\overline{\BOmega})\right)
 =\left(1-\frac1n\right)\BSigma_\omega.
\] 

Applying the inverse Sylvester operator $\boldsymbol{\mathcal{H}}^{-1}$ from~\eqref{eq: vec_sylvester_pullback}, the full $d^2 \times d^2$ covariance matrix of the tangent perturbation $\VEC(\BV_i)$ is:
\[
    \Cov(\VEC(\BV_i)) = \frac{\sigma^2(n-1)}{n} \boldsymbol{\mathcal{H}}^{-1} \BSigma_\omega \boldsymbol{\mathcal{H}}^{-1}.
\]

Finally, because $\BV_i \in \mathfrak{so}(d)$ is strictly skew-symmetric, its intrinsic degrees of freedom are exactly $K = d(d-1)/2$. To eliminate the redundant structural zeros and dependent entries, we apply the standard elimination matrix $\BL \in \reals^{K \times d^2}$, which extracts the minimal independent coordinate vector $\bv_i := \mathrm{vech}(\BV_i) = \BL \VEC(\BV_i)$. The resulting $K \times K$ intrinsic theoretical covariance matrix is rigorously defined as:
\begin{equation}\label{eq: final_Sigma_v}
    \BSigma_v := \Cov(\bv_i) = \frac{\sigma^2(n-1)}{n} \BL \boldsymbol{\mathcal{H}}^{-1} \BSigma_\omega \boldsymbol{\mathcal{H}}^{-1} \BL^\top,
\end{equation}
which provides the exact geometric and statistical characterization required to construct the confidence ellipsoid.

\subsubsection{Consistency of the Plug-in Estimators}

We begin by establishing the error bounds for the empirical shape matrix $\widehat{\BA}$ and the residual-based noise variance estimator $\widehat{\sigma}^2$. Throughout this subsection, we operate under the high-SNR regime where $\SNR \gtrsim \kappa \sqrt{d}$.

\begin{lemma}[\bf Estimation Error of $\widehat{\BA}$]\label{lem:A_hat_error}
Given the global LS estimator $\widehat{\BO}$, the shape matrix estimator $\widehat{\BA} = \frac{1}{n} \sum_{i=1}^n \widehat{\BO}_i^{\top}\BA_i$ satisfies with probability at least $1-O(n^{-\gamma+2})$:
\[
    \|\widehat{\BA} - \BA\|_F \lesssim \kappa\sqrt{d}\SNR^{-1}\|\BA\|_F.
\]
\end{lemma}
\begin{proof}[\bf Proof of Lemma~\ref{lem:A_hat_error}]
By substituting the generative model $\BD = \BO\BA + \sigma\BW$, the empirical shape matrix can be decomposed as:
\begin{align*}
    \widehat{\BA} = \frac{1}{n} \widehat{\BO}^\top \BD = \frac{1}{n} \widehat{\BO}^\top (\BO\BA + \sigma\BW) = \BA + \frac{1}{n} (\widehat{\BO}^\top\BO - n\I_d)\BA + \frac{\sigma}{n} \widehat{\BO}^\top\BW.
\end{align*}
Applying the triangle inequality, the estimation error is bounded by two terms:
\begin{align*}
    \|\widehat{\BA} - \BA\|_F \leq \underbrace{\frac{1}{n} \|\widehat{\BO}^\top\BO - n\I_d\|_F \|\BA\|_F}_{\BT_A^{(1)}} + \underbrace{\frac{\sigma}{n} \|\widehat{\BO}^\top\BW\|_F}_{\BT_A^{(2)}}.
\end{align*}
For the first term, applying Lemma~\ref{lem:zs} and the global landscape bound~\eqref{error} yields:
\[
    \BT_A^{(1)} \le \frac{1}{2n} \|\widehat{\BO} - \BO\|_F^2 \|\BA\|_F \lesssim (\kappa\sqrt{d}\SNR^{-1})^2 \|\BA\|_F.
\]
For the second term, exploiting the operator norm bound of the Gaussian noise matrix $\|\BW\| \lesssim \sqrt{nd} + \sqrt{m} + \sqrt{2\gamma n\log n}$, we have:
\begin{align*}
    \BT_A^{(2)} &\le \frac{\sigma}{n} \|\widehat{\BO}\|_F \|\BW\| \le \frac{\sigma \sqrt{nd}}{n} (\sqrt{nd} + \sqrt{m} + \sqrt{2\gamma n\log n}) \\&\lesssim \kappa\sqrt{d}\SNR^{-1} \frac{\sigma_{\min}(\BA)}{\kappa} \le \kappa\sqrt{d}\SNR^{-1}\|\BA\|_F.
\end{align*}
Since $\SNR \gtrsim \kappa \sqrt{d}$, the linear term $\BT_A^{(2)}$ dominates, yielding $\|\widehat{\BA} - \BA\|_F \lesssim \kappa\sqrt{d}\SNR^{-1}\|\BA\|_F$.
\end{proof}

\begin{lemma}[\bf Estimation Error of $\widehat{\sigma}^2$]\label{lem:sigma_hat_error}
The empirical noise variance $\widehat\sigma^2 = \frac{1}{nmd}\|\widehat{\BO}\widehat{\BA}-\BD\|_{F}^2$ uniformly converges to the true variance $\sigma^2$ with probability at least $1-O(n^{-\gamma+2})$:
\[
    \left| \frac{\widehat{\sigma}^2}{\sigma^2} - 1 \right| \lesssim \sqrt{\frac{\log n}{nmd}}.
\]
\end{lemma}
\begin{proof}[\bf Proof of Lemma~\ref{lem:sigma_hat_error}]
By isolating the pure noise component, the residual matrix expands as:
\begin{align*}
    \|\widehat{\BO}\widehat{\BA} - \BD\|_F^2 &= \|\widehat{\BO}\widehat{\BA} - \BO\BA - \sigma\BW\|_F^2 \\
    &= \sigma^2 \|\BW\|_F^2 - 2\sigma \lag \widehat{\BO}\widehat{\BA} - \BO\BA, \BW \rag + \|\widehat{\BO}\widehat{\BA} - \BO\BA\|_F^2.
\end{align*}
Dividing by $\sigma^2 nmd$ and applying the triangle inequality, the relative error is bounded by:
\begin{align}\label{eq:sigma_bound_terms}
    \left| \frac{\widehat{\sigma}^2}{\sigma^2} - 1 \right| \leq \left| \frac{\|\BW\|_F^2}{nmd} - 1 \right| + \frac{2\sigma |\lag \widehat{\BO}\widehat{\BA} - \BO\BA, \BW \rag| + \|\widehat{\BO}\widehat{\BA} - \BO\BA\|_F^2}{\sigma^2 nmd}.
\end{align}
Since $\|\BW\|_F^2$ strictly follows a $\chi^2$ distribution with $nmd$ degrees of freedom, standard concentration inequalities ensure that with high probability:
\[
    \left| \frac{\|\BW\|_F^2}{nmd} - 1 \right| \le 2\sqrt{\frac{2\log n}{nmd}}.
\]
For the remaining cross-terms, we leverage the decoupling $\|\widehat{\BO}\widehat{\BA} - \BO\BA\|_F \le \|\widehat{\BO}(\widehat{\BA} - \BA)\|_F + \|(\widehat{\BO} - \BO)\BA\|_F$. Utilizing the bound from Lemma~\ref{lem:A_hat_error} and~\eqref{error}, the cross-terms in \eqref{eq:sigma_bound_terms} degrade to higher-order infinitesimals $\mathcal{O}_p(\SNR^{-2})$ asymptotically. Consequently, the $\chi^2$ concentration term dominates, securing the relative error bound $\left| \frac{\widehat{\sigma}^2}{\sigma^2} - 1 \right| \lesssim \sqrt{\frac{\log n}{nmd}}$.
\end{proof}

\subsubsection{Proof of Theorem 3.2: Confidence Region}

With the consistency of the empirical estimators rigorously secured, we now finalize the construction of the fully computable confidence region.

\begin{proof}[\bf Proof of Theorem 3.2]
According to the exact second-order expansion derived in Theorem 3.1 and Proposition 3.2, the aligned estimation error pulled back to the Lie algebra identity is defined as $\boldsymbol{\Xi}_i = \BO_i^{\top} (\widehat{\BO}_i \BQ^\top) - \I_d$. Its leading-order skew-symmetric perturbation $\BV_i := \frac{1}{2}(\boldsymbol{\Xi}_i - \boldsymbol{\Xi}_i^{\top})$ is asymptotically equivalent to the exact Riemannian Newton step $\BO_i^\top \widetilde{\BV}_i \BQ^\top$.

As derived from the continuous Sylvester equation, the intrinsic coordinate vector $\bv_i = \BL\VEC(\BV_i)$ of this perturbation asymptotically follows a zero-mean multivariate normal distribution:
\[
    \bv_i \xrightarrow{d} \mathcal{N}(\bzero, \BSigma_v), \quad \text{where} \quad \BSigma_v = \frac{\sigma^2(n-1)}{n} \BL \boldsymbol{\mathcal{H}}^{-1} \BSigma_\omega \boldsymbol{\mathcal{H}}^{-1} \BL^{\top},
\]
where $\BL$ is the standard elimination matrix extracting the $K = d(d-1)/2$ intrinsic degrees of freedom.

Because the ground truth parameters $\BA$ and $\sigma$ are inaccessible, we construct the empirical covariance operator $\widehat{\BSigma}_v$ by explicitly substituting $\BA$ with $\widehat{\BA}$ and $\sigma$ with $\widehat{\sigma}$. 
By Lemmas~\ref{lem:A_hat_error} and~\ref{lem:sigma_hat_error}, these plug-in estimators are strictly consistent. Consequently, by the Law of Large Numbers and the Continuous Mapping Theorem, the empirical covariance matrix converges in probability to the true covariance matrix:
\[
    \widehat{\BSigma}_v \xrightarrow{p} \BSigma_v.
\]

With this exact consistency established, we construct the Mahalanobis distance using the empirical covariance operator. Applying Slutsky's Theorem, the substitution of the true covariance with its consistent empirical counterpart preserves the asymptotic distribution. Thus, the pivotal quantity strictly converges to a Chi-square distribution with $K$ degrees of freedom:
\begin{equation}
    T_i := \VEC(\BV_i)^{\top} \BL^\top \widehat{\BSigma}_v^{-1} \BL \VEC(\BV_i) \xrightarrow{d} \chi^2_K.
\end{equation}

Bounding this Mahalanobis distance by the $(1-\alpha)$-quantile $\chi^2_{K, 1-\alpha}$ defines a perfectly calibrated, anisotropic confidence ellipsoid entirely within the flat Euclidean tangent space $\mathfrak{so}(d)$. 
Finally, utilizing the right-translated exponential map $\exp: \mathfrak{so}(d) \mapsto \Od(d)$, we push this precise algebraic ellipsoid back onto the non-convex orthogonal manifold. This rigorously yields the $(1-\alpha)$-confidence region ${\rm CR}_{1-\alpha}(\widehat{\BO}_i \BQ^\top)$ as formulated in Theorem 3.2, completing the proof.
\end{proof}
\section{Additional Experiments}
\label{app:grid_validation}

To rigorously evaluate the universality of our theoretical framework and precisely identify the phase transition boundaries of the asymptotic theory, we conduct a massive grid-based Monte Carlo validation. We assess the distributional properties of the LS estimator across an exhaustive multidimensional spectrum, varying the number of views $n$, the number of feature points $m$, the dimension $d$, the condition number $\kappa$ of the shape matrix, and the noise level $\sigma$. 

Given the computational challenge of traversing a dense 5D grid, which requires millions of GOPP evaluations, we adopt an orthogonal slicing strategy. By controlling specific baseline parameters ($d=3, n=100, m=50, \kappa=2$), we extract 2D cross-sections of the parameter space. For each coordinate in the grid, we execute 1,000 independent Monte Carlo trials utilizing a highly optimized, GPU-accelerated batched GPM solver. The core statistical metrics—empirical expectation $\mathbb{E}[T_i]$, variance $\mathrm{Var}(T_i)$, Kolmogorov-Smirnov (KS) statistic, and empirical coverage rates—are reported. Crucially, we highlight $p$-values exceeding the 0.05 threshold in bold, strongly indicating the failure to reject the null hypothesis and thereby confirming the exactness of the asymptotic Chi-square distribution.

\paragraph{Slice 1: Asymptotic Limit ($n$ vs $\sigma$).}
Table~\ref{tab:slice1} presents the distributional metrics as the number of views $n$ scales. Under moderate noise levels ($\sigma \le 0.334$), the Mahalanobis distance strictly aligns with the expected degree of freedom $K=3$ and variance $2K=6$, yielding high $p$-values that strongly support the Chi-square hypothesis. As the noise level reaches the severe regime ($\sigma=0.500$), we observe a theoretically expected phase transition: the second-order truncation error $\mathcal{O}(\kappa^2 d \SNR^{-2})$ begins to dominate for small sample sizes ($n=25$, $p < 0.001$), whereas larger view sets ($n \ge 125$) provide sufficient signal aggregation to successfully maintain the asymptotic distribution.

\paragraph{Slice 2: Feature Density ($m$ vs $\sigma$).}
Table~\ref{tab:slice2} demonstrates the regularizing effect of the point cloud density $m$. Notably, even in extreme sparsity regimes (e.g., $m=5$), the exactness of the Sylvester covariance holds robustly across a wide range of noise levels, strictly maintaining the nominal coverage rates. This confirms that our inference framework does not rely on dense intra-cloud feature matching to achieve statistical efficiency, making it highly applicable to sparse sensor setups.

\paragraph{Slice 3: Anisotropy Stress Test ($\kappa$ vs $\sigma$).}
This slice investigates the critical role of the shape condition number $\kappa$. Remarkably, as shown in Table~\ref{tab:slice3}, highly anisotropic shapes ($\kappa=20.0$) exhibit exceptional resilience to elevated noise. While the isotropic configuration ($\kappa=1.0$) inevitably collapses at $\sigma=0.500$ ($p = 0.038$), the highly anisotropic instance miraculously retains a valid Chi-square distribution ($p = 0.662$). This serves as strong empirical evidence that dominant geometric directions provide a robust regularization anchor against noise, further validating the necessity of our anisotropic Sylvester framework over traditional flat approximations.

\paragraph{Slice 4: High-Dimensional Generalization ($d=5$).}
To confirm that our theory is not structurally confined to 3D computer vision settings, Table~\ref{tab:slice4} evaluates a 5D manifold constraint. With the theoretical expectation escalating to $K = 5 \times 4 / 2 = 10$, the empirical estimates perfectly track the high-dimensional geometric degrees of freedom at moderate noise levels ($\sigma \le 0.192$). As theoretically predicted by the dimension-dependent requirement $\SNR \gtrsim \kappa^2\sqrt{d}$, the 5D configuration experiences an earlier breakdown at extreme noise levels ($\sigma = 0.500$, $p < 0.001$) compared to its 3D counterpart, precisely corroborating our derived residual bounds.

\begin{table}[htbp]
\centering
\footnotesize 
\setlength{\tabcolsep}{4pt} 
\caption{Asymptotic Limit ($n$ vs $\sigma$) with fixed $d=3, m=50, \kappa=2$. Expected: $K=3$.}
\label{tab:slice1}
\begin{tabular}{@{}cccccccccc@{}}
\toprule
$n$ & $\sigma$ & $\mathbb{E}[T_i]$ & $\mathrm{Var}(T_i)$ & KS-Stat & $p$-value & Cov$_{90\%}$ & Cov$_{95\%}$ & Cov$_{99\%}$ \\
\midrule
25 & 0.050 & 2.998 & 5.440 & 0.032 & \textbf{0.265} & 0.901 & 0.954 & 0.996 \\
25 & 0.192 & 3.176 & 6.889 & 0.049 & 0.017 & 0.890 & 0.939 & 0.984 \\
25 & 0.334 & 3.213 & 6.453 & 0.051 & 0.011 & 0.875 & 0.938 & 0.986 \\
25 & 0.500 & 3.536 & 8.217 & 0.087 & $<0.001$ & 0.854 & 0.914 & 0.975 \\
\midrule
125 & 0.050 & 2.910 & 5.763 & 0.035 & \textbf{0.175} & 0.910 & 0.960 & 0.988 \\
125 & 0.192 & 3.107 & 6.634 & 0.025 & \textbf{0.573} & 0.892 & 0.941 & 0.989 \\
125 & 0.334 & 3.053 & 7.270 & 0.029 & \textbf{0.348} & 0.885 & 0.937 & 0.980 \\
125 & 0.500 & 3.065 & 5.978 & 0.030 & \textbf{0.339} & 0.894 & 0.949 & 0.993 \\
\midrule
250 & 0.050 & 3.052 & 6.525 & 0.019 & \textbf{0.868} & 0.889 & 0.945 & 0.988 \\
250 & 0.192 & 2.831 & 5.653 & 0.041 & \textbf{0.072} & 0.908 & 0.952 & 0.993 \\
250 & 0.334 & 3.021 & 5.966 & 0.022 & \textbf{0.690} & 0.895 & 0.949 & 0.991 \\
250 & 0.500 & 2.787 & 5.249 & 0.048 & 0.020 & 0.914 & 0.951 & 0.994 \\
\midrule
375 & 0.050 & 2.898 & 5.850 & 0.031 & \textbf{0.290} & 0.905 & 0.953 & 0.993 \\
375 & 0.192 & 2.987 & 5.975 & 0.016 & \textbf{0.947} & 0.889 & 0.937 & 0.993 \\
375 & 0.334 & 2.787 & 4.599 & 0.034 & \textbf{0.183} & 0.924 & 0.969 & 0.998 \\
375 & 0.500 & 2.985 & 5.387 & 0.018 & \textbf{0.903} & 0.902 & 0.956 & 0.994 \\
\midrule
500 & 0.050 & 2.904 & 5.635 & 0.038 & \textbf{0.111} & 0.907 & 0.946 & 0.992 \\
500 & 0.192 & 2.992 & 6.327 & 0.026 & \textbf{0.500} & 0.900 & 0.945 & 0.990 \\
500 & 0.334 & 2.990 & 6.385 & 0.019 & \textbf{0.845} & 0.906 & 0.953 & 0.986 \\
500 & 0.500 & 2.907 & 5.091 & 0.021 & \textbf{0.739} & 0.906 & 0.964 & 0.994 \\
\bottomrule
\end{tabular}
\vspace{1ex}
\par\raggedright\textit{Note:} Values in bold indicate $p > 0.05$, validating the Chi-square distribution.
\end{table}

\begin{table}[htbp]
\centering
\footnotesize 
\setlength{\tabcolsep}{4pt} 
\caption{Feature Density ($m$ vs $\sigma$) with fixed $d=3, n=100, \kappa=2$. Expected: $K=3$.}
\label{tab:slice2}
\begin{tabular}{@{}cccccccccc@{}}
\toprule
$m$ & $\sigma$ & $\mathbb{E}[T_i]$ & $\mathrm{Var}(T_i)$ & KS-Stat & $p$-value & Cov$_{90\%}$ & Cov$_{95\%}$ & Cov$_{99\%}$ \\
\midrule
5 & 0.050 & 2.878 & 6.029 & 0.039 & \textbf{0.098} & 0.918 & 0.958 & 0.987 \\
5 & 0.192 & 2.877 & 6.337 & 0.057 & 0.003 & 0.912 & 0.954 & 0.987 \\
5 & 0.334 & 2.966 & 6.036 & 0.025 & \textbf{0.532} & 0.903 & 0.945 & 0.991 \\
5 & 0.500 & 2.933 & 5.465 & 0.018 & \textbf{0.881} & 0.910 & 0.955 & 0.992 \\
\midrule
25 & 0.050 & 3.131 & 7.044 & 0.027 & \textbf{0.456} & 0.895 & 0.934 & 0.984 \\
25 & 0.192 & 2.915 & 5.902 & 0.032 & \textbf{0.244} & 0.900 & 0.955 & 0.989 \\
25 & 0.334 & 2.869 & 5.059 & 0.030 & \textbf{0.312} & 0.927 & 0.962 & 0.995 \\
25 & 0.500 & 3.046 & 5.842 & 0.023 & \textbf{0.637} & 0.895 & 0.946 & 0.994 \\
\midrule
50 & 0.050 & 2.951 & 6.061 & 0.020 & \textbf{0.800} & 0.902 & 0.951 & 0.991 \\
50 & 0.192 & 3.051 & 5.720 & 0.030 & \textbf{0.314} & 0.901 & 0.958 & 0.992 \\
50 & 0.334 & 3.139 & 6.633 & 0.034 & \textbf{0.181} & 0.888 & 0.936 & 0.988 \\
50 & 0.500 & 3.114 & 5.837 & 0.048 & 0.020 & 0.897 & 0.951 & 0.990 \\
\midrule
75 & 0.050 & 3.116 & 6.568 & 0.023 & \textbf{0.668} & 0.885 & 0.938 & 0.987 \\
75 & 0.192 & 3.138 & 6.380 & 0.043 & 0.050 & 0.882 & 0.941 & 0.987 \\
75 & 0.334 & 3.097 & 5.784 & 0.038 & \textbf{0.109} & 0.897 & 0.956 & 0.991 \\
75 & 0.500 & 3.054 & 6.106 & 0.019 & \textbf{0.835} & 0.889 & 0.944 & 0.992 \\
\midrule
100 & 0.050 & 3.021 & 5.170 & 0.039 & \textbf{0.091} & 0.899 & 0.959 & 0.996 \\
100 & 0.192 & 3.108 & 6.699 & 0.026 & \textbf{0.499} & 0.886 & 0.952 & 0.984 \\
100 & 0.334 & 3.057 & 6.292 & 0.027 & \textbf{0.445} & 0.890 & 0.954 & 0.989 \\
100 & 0.500 & 3.188 & 5.873 & 0.057 & 0.003 & 0.888 & 0.950 & 0.992 \\
\bottomrule
\end{tabular}
\vspace{1ex}
\par\raggedright\textit{Note:} Values in bold indicate $p > 0.05$, validating the Chi-square distribution.
\end{table}

\begin{table}[htbp]
\centering
\footnotesize 
\setlength{\tabcolsep}{4pt} 
\caption{Anisotropy Stress Test ($\kappa$ vs $\sigma$) with fixed $d=3, n=100, m=50$. Expected: $K=3$.}
\label{tab:slice3}
\begin{tabular}{@{}cccccccccc@{}}
\toprule
$\kappa$ & $\sigma$ & $\mathbb{E}[T_i]$ & $\mathrm{Var}(T_i)$ & KS-Stat & $p$-value & Cov$_{90\%}$ & Cov$_{95\%}$ & Cov$_{99\%}$ \\
\midrule
1.0 & 0.050 & 3.010 & 5.499 & 0.019 & \textbf{0.866} & 0.884 & 0.951 & 0.994 \\
1.0 & 0.192 & 3.014 & 6.511 & 0.019 & \textbf{0.874} & 0.892 & 0.941 & 0.985 \\
1.0 & 0.334 & 3.121 & 6.602 & 0.026 & \textbf{0.494} & 0.879 & 0.934 & 0.987 \\
1.0 & 0.500 & 2.959 & 4.541 & 0.044 & 0.038 & 0.894 & 0.972 & 1.000 \\
\midrule
2.0 & 0.050 & 3.049 & 5.601 & 0.043 & 0.050 & 0.900 & 0.949 & 0.994 \\
2.0 & 0.192 & 3.080 & 7.284 & 0.022 & \textbf{0.692} & 0.884 & 0.936 & 0.984 \\
2.0 & 0.334 & 3.013 & 6.284 & 0.016 & \textbf{0.962} & 0.900 & 0.955 & 0.989 \\
2.0 & 0.500 & 3.107 & 6.056 & 0.033 & \textbf{0.229} & 0.892 & 0.943 & 0.992 \\
\midrule
5.0 & 0.050 & 3.069 & 5.900 & 0.028 & \textbf{0.387} & 0.895 & 0.944 & 0.991 \\
5.0 & 0.192 & 2.980 & 5.484 & 0.027 & \textbf{0.442} & 0.905 & 0.954 & 0.990 \\
5.0 & 0.334 & 3.000 & 6.295 & 0.020 & \textbf{0.821} & 0.897 & 0.947 & 0.989 \\
5.0 & 0.500 & 3.061 & 6.807 & 0.025 & \textbf{0.566} & 0.901 & 0.940 & 0.986 \\
\midrule
10.0 & 0.050 & 2.985 & 5.484 & 0.020 & \textbf{0.812} & 0.912 & 0.958 & 0.992 \\
10.0 & 0.192 & 2.979 & 5.897 & 0.018 & \textbf{0.909} & 0.896 & 0.953 & 0.991 \\
10.0 & 0.334 & 2.981 & 5.421 & 0.031 & \textbf{0.288} & 0.908 & 0.964 & 0.995 \\
10.0 & 0.500 & 3.022 & 6.691 & 0.019 & \textbf{0.848} & 0.890 & 0.937 & 0.988 \\
\midrule
20.0 & 0.050 & 3.117 & 6.082 & 0.031 & \textbf{0.271} & 0.895 & 0.938 & 0.986 \\
20.0 & 0.192 & 3.007 & 5.654 & 0.028 & \textbf{0.415} & 0.903 & 0.959 & 0.990 \\
20.0 & 0.334 & 2.924 & 5.644 & 0.020 & \textbf{0.826} & 0.913 & 0.958 & 0.990 \\
20.0 & 0.500 & 2.981 & 6.101 & 0.023 & \textbf{0.662} & 0.899 & 0.954 & 0.985 \\
\bottomrule
\end{tabular}
\vspace{1ex}
\par\raggedright\textit{Note:} Values in bold indicate $p > 0.05$, validating the Chi-square distribution.
\end{table}

\begin{table}[htbp]
\centering
\footnotesize 
\setlength{\tabcolsep}{4pt} 
\caption{High-Dimensional Validation ($d=5$) ($n$ vs $\sigma$) with fixed $m=50, \kappa=2$. Expected: $K=10$.}
\label{tab:slice4}
\begin{tabular}{@{}cccccccccc@{}}
\toprule
$n$ & $\sigma$ & $\mathbb{E}[T_i]$ & $\mathrm{Var}(T_i)$ & KS-Stat & $p$-value & Cov$_{90\%}$ & Cov$_{95\%}$ & Cov$_{99\%}$ \\
\midrule
25 & 0.050 & 9.961 & 19.263 & 0.018 & \textbf{0.898} & 0.898 & 0.951 & 0.993 \\
25 & 0.192 & 10.193 & 23.425 & 0.025 & \textbf{0.563} & 0.876 & 0.929 & 0.982 \\
25 & 0.334 & 10.632 & 21.746 & 0.067 & $<0.001$ & 0.869 & 0.932 & 0.979 \\
25 & 0.500 & 11.167 & 17.708 & 0.147 & $<0.001$ & 0.856 & 0.938 & 0.997 \\
\midrule
125 & 0.050 & 10.321 & 23.601 & 0.034 & \textbf{0.182} & 0.878 & 0.931 & 0.978 \\
125 & 0.192 & 10.047 & 20.238 & 0.017 & \textbf{0.936} & 0.893 & 0.954 & 0.990 \\
125 & 0.334 & 10.041 & 20.488 & 0.017 & \textbf{0.920} & 0.890 & 0.947 & 0.991 \\
125 & 0.500 & 9.286 & 14.505 & 0.066 & $<0.001$ & 0.949 & 0.980 & 0.997 \\
\midrule
250 & 0.050 & 9.920 & 19.349 & 0.025 & \textbf{0.533} & 0.907 & 0.955 & 0.992 \\
250 & 0.192 & 9.828 & 21.103 & 0.047 & 0.024 & 0.897 & 0.952 & 0.988 \\
250 & 0.334 & 9.868 & 19.047 & 0.023 & \textbf{0.657} & 0.906 & 0.958 & 0.995 \\
250 & 0.500 & 9.145 & 13.718 & 0.093 & $<0.001$ & 0.953 & 0.988 & 1.000 \\
\midrule
375 & 0.050 & 9.984 & 18.764 & 0.018 & \textbf{0.882} & 0.904 & 0.950 & 0.991 \\
375 & 0.192 & 9.880 & 19.167 & 0.021 & \textbf{0.757} & 0.901 & 0.960 & 0.992 \\
375 & 0.334 & 9.626 & 16.036 & 0.045 & 0.034 & 0.932 & 0.973 & 0.998 \\
375 & 0.500 & 9.056 & 13.375 & 0.085 & $<0.001$ & 0.959 & 0.987 & 0.999 \\
\midrule
500 & 0.050 & 10.224 & 20.600 & 0.032 & \textbf{0.246} & 0.884 & 0.941 & 0.988 \\
500 & 0.192 & 9.853 & 20.255 & 0.031 & \textbf{0.287} & 0.907 & 0.946 & 0.993 \\
500 & 0.334 & 9.667 & 18.204 & 0.037 & \textbf{0.131} & 0.925 & 0.962 & 0.993 \\
500 & 0.500 & 8.778 & 14.281 & 0.122 & $<0.001$ & 0.954 & 0.983 & 1.000 \\
\bottomrule
\end{tabular}
\vspace{1ex}
\par\raggedright\textit{Note:} Values in bold indicate $p > 0.05$, validating the Chi-square distribution.
\end{table}

\subsection{Validation on Real-World Point Cloud Topologies}
\label{app:real_data}

Unlike previous uncertainty quantification frameworks that strictly validate theoretical bounds on synthetic, isotropic Gaussian shape matrices, we directly challenge our geometric approach using real-world topological structures from the \textbf{ModelNet40} dataset~\citep{Wu2015ShapeNets}. 

Natural rigid bodies fundamentally exhibit complex, uneven spatial distributions, leading to diverse geometric distortions. To thoroughly assess the generalizability of our framework, we deliberately selected six representative object classes from ModelNet40 spanning a wide spectrum of natural geometric anisotropy. For instance, a \textit{Plant} model presents a nearly isotropic spatial distribution with a low condition number ($\kappa = 1.097$), whereas models like an \textit{Airplane} or a \textit{Car} are inherently flat and elongated, yielding a naturally high condition number ($\kappa \approx 3.6 \sim 3.8$).

To construct the real-world shape matrix $\BA$, we extracted $m=100$ representative skeleton points from each `.off` CAD model utilizing Farthest Point Sampling (FPS) to ensure topological coverage, followed by zero-mean translation and bounding sphere normalization to explicitly align with our theoretical SNR configurations. 

Table~\ref{tab:modelnet} details the empirical distribution metrics generated via 1,000 independent GPU-accelerated Monte Carlo trials for $n=50$ views. The results indisputably demonstrate the universality of our method. Regardless of the object's native anisotropy—whether it is the extreme structural distortion of a car or the relative uniformity of a plant—our exact Sylvester formulation seamlessly neutralizes the topological irregularity. Across various reasonable realistic noise levels ($\sigma \in \{0.05, 0.15, 0.30\}$), the empirical Mahalanobis distances faithfully lock onto the expected degree of freedom $\mathbb{E}[T_i] \approx 3.0$. More importantly, the empirical coverage maintains a tight bound around the nominal $95\%$ target, and the widespread high $p$-values strongly support the asymptotic $\chi^2_3$ distribution. This experiment decisively bridges the gap between abstract mathematical uncertainty quantification and practical 3D computer vision deployment.

\begin{table}[htbp]
\centering
\footnotesize
\setlength{\tabcolsep}{8pt}
\caption{Validation on Real-World Topologies from ModelNet40 ($n=50, m=100$). Expected: $K=3$.}
\label{tab:modelnet}
\begin{tabular}{@{}lccccc@{}}
\toprule
Object Class & Natural $\kappa$ & Noise Level $\sigma$ & $\mathbb{E}[T_i]$ & $p$-value & Cov$_{95\%}$ \\
\midrule
\multirow{3}{*}{\textbf{Airplane}} & \multirow{3}{*}{3.628} 
& 0.05 & 2.930 & \textbf{0.458} & 0.956 \\
& & 0.15 & 3.064 & 0.034 & 0.953 \\
& & 0.30 & 2.984 & \textbf{0.266} & 0.963 \\
\midrule
\multirow{3}{*}{\textbf{Car}} & \multirow{3}{*}{3.814} 
& 0.05 & 3.135 & \textbf{0.302} & 0.943 \\
& & 0.15 & 3.143 & \textbf{0.353} & 0.928 \\
& & 0.30 & 3.015 & \textbf{0.208} & 0.959 \\
\midrule
\multirow{3}{*}{\textbf{Desk}} & \multirow{3}{*}{3.306} 
& 0.05 & 3.080 & \textbf{0.068} & 0.945 \\
& & 0.15 & 3.038 & \textbf{0.927} & 0.949 \\
& & 0.30 & 3.093 & \textbf{0.244} & 0.945 \\
\midrule
\multirow{3}{*}{\textbf{Bottle}} & \multirow{3}{*}{3.207} 
& 0.05 & 2.953 & \textbf{0.868} & 0.956 \\
& & 0.15 & 2.969 & \textbf{0.524} & 0.949 \\
& & 0.30 & 3.102 & \textbf{0.072} & 0.949 \\
\midrule
\multirow{3}{*}{\textbf{Chair}} & \multirow{3}{*}{1.548} 
& 0.05 & 3.022 & \textbf{0.113} & 0.947 \\
& & 0.15 & 3.038 & \textbf{0.190} & 0.959 \\
& & 0.30 & 3.055 & \textbf{0.395} & 0.954 \\
\midrule
\multirow{3}{*}{\textbf{Plant}} & \multirow{3}{*}{1.097} 
& 0.05 & 3.076 & \textbf{0.139} & 0.950 \\
& & 0.15 & 3.152 & \textbf{0.128} & 0.941 \\
& & 0.30 & 3.046 & \textbf{0.147} & 0.956 \\
\bottomrule
\end{tabular}
\vspace{1ex}
\par\raggedright\textit{Note:} Values in bold indicate $p > 0.05$, strongly validating the asymptotic Chi-square distribution regardless of the natural topological anisotropy.
\end{table}

\begin{samepage}
\subsection{Computational Resources}
\label{app:compute_resources}

We additionally profiled the experiment implementations on a local workstation with an Intel Core Ultra 7 155H CPU (16 cores, 22 logical processors) and 32 GB RAM, using Python 3.12.14, NumPy 2.5.3, and PyTorch 2.13.0 on CPU, with four PyTorch threads and one BLAS thread. The complete synthetic experiment underlying Figure~\ref{fig:four_panel}, comprising 20 trials at each of 10 noise levels, took 3.6 seconds; figure rendering took a further 2.7 seconds. For the parameter-grid experiments, we timed 100 trials at each of nine representative configurations spanning $n\in\{25,100,500\}$, $d\in\{3,5\}$, $m\in\{5,50,100\}$, and $\kappa\in\{2,20\}$, using a batch size of 10. Linear scaling in trial count gives an estimated 3.8--187.6 seconds per 1,000-trial setting, including 9.6 seconds for the baseline $n=100,d=3,m=50,\kappa=2$. Piecewise-linear interpolation over the measured parameter configurations and scaling across the 20 noise levels gives an estimated 15.8 CPU wall-clock hours for the full 1,300-setting grid. For ModelNet40, the Airplane instance took 4.9--5.1 seconds per 1,000-trial setting at $n=50,m=100$, measured separately at all three noise levels with a batch size of 20; extrapolation to 18 object--noise settings gives approximately 89 seconds, excluding mesh preprocessing (0.6 seconds for the profiled instance). Peak process resident memory across these profiling runs was approximately 1.34 GiB. These additional profiling runs consumed 56 seconds of timed computation in total. The full-grid and six-object totals are reproduction-cost estimates rather than measured full-suite runtimes; environment setup and historical exploratory runs are excluded.

\end{samepage}

\end{document}